\pdfoutput=1
\documentclass[11pt]{article}

\usepackage[final]{acl}

\usepackage{times}
\usepackage{latexsym}

\usepackage[T1]{fontenc}

\usepackage[utf8]{inputenc}

\usepackage{microtype}

\usepackage{inconsolata}

\usepackage{graphicx}
\usepackage{xurl}

\usepackage{booktabs}
\usepackage{amsmath}
\usepackage{amssymb}
\usepackage{mathptmx}
\usepackage{array}
\usepackage{tabularx}
\usepackage{longtable}
\usepackage{multirow}
\usepackage{makecell}
\usepackage{colortbl}
\usepackage{adjustbox}
\usepackage{tikz}
\usetikzlibrary{positioning, arrows.meta, calc}
\usepackage{forest}

\newcolumntype{Y}{>{\raggedright\arraybackslash}X}
\definecolor{groupbg}{gray}{0.88}

\newsavebox{\vlmtaxbox}
\definecolor{axisbg}{RGB}{255,253,200}
\definecolor{branchbg}{RGB}{210,228,255}
\definecolor{subbg}{RGB}{225,240,220}
\definecolor{leafbg}{RGB}{248,248,248}
\definecolor{linecol}{RGB}{70,70,70}
\definecolor{Cdatab}{RGB}{80,145,80}   \definecolor{Cdataf}{RGB}{210,235,210}
\definecolor{Cvisb} {RGB}{150,148,142} \definecolor{Cvisf} {RGB}{235,233,229}
\definecolor{Cencb} {RGB}{110,100,200} \definecolor{Cencf} {RGB}{225,220,248}
\definecolor{Cllmb} {RGB}{160,130,30}  \definecolor{Cllmf} {RGB}{255,246,178}
\definecolor{Cactb} {RGB}{200,90,60}   \definecolor{Cactf} {RGB}{255,218,205}
\definecolor{Crobob}{RGB}{150,148,142} \definecolor{Crobof}{RGB}{235,233,229}
\definecolor{Cdepb} {RGB}{60,120,195}  \definecolor{Cdepf} {RGB}{205,222,248}

\definecolor{PdH}{RGB}{75,138,75}   \definecolor{PdF}{RGB}{222,242,220} \definecolor{PdT}{RGB}{30,80,30}
\definecolor{PeH}{RGB}{100,90,190}  \definecolor{PeF}{RGB}{232,228,252} \definecolor{PeT}{RGB}{55,45,140}
\definecolor{PlH}{RGB}{150,120,25}  \definecolor{PlF}{RGB}{255,248,192} \definecolor{PlT}{RGB}{85,65,10}
\definecolor{PxH}{RGB}{185,108,40}  \definecolor{PxF}{RGB}{255,232,198} \definecolor{PxT}{RGB}{110,55,15}
\definecolor{PbH}{RGB}{55,115,188}  \definecolor{PbF}{RGB}{210,226,250} \definecolor{PbT}{RGB}{20,65,130}

\newlength{\PW}
\newlength{\PH}
\newlength{\PanW}

\tikzset{
  pipe/.style 2 args={
    draw=#1, fill=#2, rounded corners=3pt,
    minimum width=\PW, minimum height=\PH,
    font=\scriptsize, text=linecol,
    align=center, inner sep=3pt, line width=0.5pt
  },
  card/.style 2 args={
    draw=#1, fill=#2, rounded corners=3pt,
    inner xsep=4pt, inner ysep=3pt,
    text width=\PanW, align=flush left,
    font=\scriptsize, line width=0.5pt
  },
  conn/.style={
    -Stealth, dashed, #1, line width=0.5pt,
    shorten >=2pt, shorten <=1pt
  },
  pipearr/.style={
    -Stealth, linecol!45, line width=0.8pt,
    shorten >=2pt, shorten <=2pt
  }
}

\newcommand{\pb}[1]{\parbox[c]{138mm}{\scriptsize\raggedright #1}}
\newcommand{\pbw}[1]{\parbox[c]{172mm}{\scriptsize\raggedright #1}}
\forestset{
  axis/.style={fill=axisbg, font=\small\bfseries,
    text width=30mm, minimum width=30mm, text centered, minimum height=10mm},
  branch/.style={fill=branchbg, font=\small,
    text width=26mm, text centered, minimum height=11mm},
  sub/.style={fill=subbg, font=\small,
    text width=26mm, text centered, minimum height=9mm},
  leaf/.style={fill=leafbg, inner sep=3pt, anchor=west},
}

\title{A Survey on Knowledge Distillation of Vision-Language Models}

\author{
  \textbf{Hoang Tran Vuong\textsuperscript{1}\textsuperscript{*}},
  \textbf{Dat Dao\textsuperscript{2}\textsuperscript{*}},
  \textbf{Pham Khanh Chi\textsuperscript{1}\textsuperscript{*}},
\\
  \textbf{Minh-Phuc Truong\textsuperscript{1}\textsuperscript{*}},
  \textbf{Quyen Tran\textsuperscript{3}},
  \textbf{Linh Ngo Van\textsuperscript{1}\textsuperscript{$\dagger$}},
\\
  \textbf{Thien Huu Nguyen\textsuperscript{4}},
  \textbf{Thanh-Toan Do\textsuperscript{5}},
  \textbf{Trung Le\textsuperscript{5}}
\\
\\
  \mdseries\textsuperscript{1}Hanoi University of Science and Technology (HUST), Vietnam\\
  \mdseries\textsuperscript{2}VinUniversity, Vietnam\\
  \mdseries\textsuperscript{3}Rutgers University, New Jersey, USA\\
  \mdseries\textsuperscript{4}University of Oregon, USA\\
  \mdseries\textsuperscript{5}Monash University, Clayton, VIC 3800, Australia
}

\begin{document}
\maketitle
\renewcommand{\thefootnote}{*}
\footnotetext[1]{These authors contributed equally to this work.}
\renewcommand{\thefootnote}{$\dagger$}
\footnotetext[1]{Corresponding author: \href{mailto:linhnv@soict.hust.edu.vn}{linhnv@soict.hust.edu.vn}}
\renewcommand*{\thefootnote}{\arabic{footnote}}
\begin{abstract}
Vision-language models (VLMs) achieve strong multimodal performance but remain expensive to deploy. Knowledge distillation (KD) is an effective approach for compressing these models and transferring their capabilities to more efficient student models. 
While KD for large language models (LLMs) is already well surveyed, no existing work provides systematic coverage of KD for VLMs, where the addition of a visual modality introduces challenges that text-only distillation does not face. This paper presents the first dedicated survey of knowledge distillation for vision-language models. We propose a unified taxonomy that organizes methods along three orthogonal views: knowledge type, teacher accessibility, and structural compatibility, use it to organize methods across major VLM distillation settings. We also survey the associated datasets and evaluation protocols, identify open challenges and outline directions for future research. We further maintain a GitHub repository at {\urlstyle{same}\url{https://github.com/HoangTran223/Awesome-Knowledge-Distillation-of-VLMs}} to compile all surveyed papers, which we will actively update. 
\end{abstract}

\section{Introduction}

Vision-language models (VLMs) integrate visual encoders with language model backbones to enable tasks requiring joint visual-linguistic understanding. Recent models such as LLaVA~\cite{liu2023visual}, InternVL~\cite{chen2024internvl}, Qwen3-VL~\cite{bai2025qwen3}, and DeepSeek-VL2~\cite{wu2024deepseek} achieve strong results on multimodal benchmarks, but their computational cost, combining billion-parameter visual encoders with large language backbones, limits deployment on resource-constrained devices. Knowledge distillation (KD)~\cite{hinton2015distilling} addresses these limits by training a compact student model to approximate a stronger teacher's behavior, retaining much of its capability at a substantially smaller size. While KD for text-only large language models (LLMs) is now well surveyed~\cite{xu2024survey, yang2025survey, moslemi2024survey, fang2026knowledge}, no existing survey provides systematic coverage of KD for VLMs, where the addition of a visual modality introduces challenges that text-only distillation does not face. KD for VLMs has consequently grown into an active research area, driven by demands across several fronts. The direct objective is compressing large multimodal models into compact students that retain multimodal reasoning capabilities at a fraction of the original cost while preserving conversational quality and visual grounding~\cite{wang2023efficientvlm, Shu2024LLaVAMoDML, cai2025llava, Feng2025EMKDDE, Lee2025GenRecalGA}. Beyond compression, KD transfers VLM representations into task-specific architectures: open-vocabulary detection~\cite{wang2023object, li2023distilling}, zero-shot segmentation~\cite{xiao20243d}, embodied navigation~\cite{Sumers2023DistillingIV}, and vision-based reinforcement learning~\cite{xu2025vlms}. A parallel line of work compresses contrastive VLMs for mobile deployment through affinity mimicking~\cite{wu2023tinyclip}, CLIP-CID~\cite{yang2025clip}, or embedding-level transfer~\cite{nair2024clip, yang2024clip}. Furthermore, self-distillation operates during VLM pretraining to strengthen cross-modal alignment without an external teacher~\cite{dong2023maskclip, jing2024fineclip, kim2025cosmos}. The broad range of these settings, each with distinct objectives, knowledge signals, and evaluation criteria, motivates a systematic survey. 

Despite this growth, no existing survey provides dedicated and in-depth coverage of KD for VLMs. Existing surveys treat distillation only peripherally: \citet{zhang2023vlmsurvey} devote one section to distilling VLM knowledge into downstream tasks, without covering generative VLM compression, CLIP distillation, or cross-modal feature alignment methods. \citet{shinde2025survey} survey efficient VLM techniques and include KD as one subsection, but do not provide a taxonomy or systematic method-level analysis of distillation approaches. Broader multimodal surveys~\cite{yin2024survey, liang2026comprehensive} cover VLM architectures, training, and evaluation, and do not treat distillation as a focus area. On the other hand, KD surveys do not address the multimodal setting: LLM-specific surveys~\cite{xu2024survey, yang2025survey, fang2026knowledge} cover text-only distillation, and general KD surveys~\cite{gou2021knowledge, mansourian2025comprehensive} mention VLMs only briefly. The result is that a researcher entering VLM distillation still lacks a single reference that systematically organizes the field: which methods exist, how they relate to each other, what knowledge signals they transfer, what teacher-access assumptions they require, how structural mismatches are handled, which evaluation settings are comparable across applications, and what problems remain open. This paper addresses this gap by providing \textbf{the first dedicated survey of knowledge distillation for vision-language models}. We observe that every VLM distillation method must answer three independent questions: \textbf{(1)}~what knowledge is transferred from teacher to student, \textbf{(2)}~what level of access to the teacher is available, and \textbf{(3)}~what structural mismatch must be bridged before transfer can occur. These questions define a taxonomy that enables systematic cross-method comparison. To ensure transparency, \textbf{our literature collection methodology is detailed explicitly in Appendix \ref{sec:collection-method}}. We also \textbf{survey datasets, evaluation protocols and their evolution in Appendix \ref{sec:vlm-datasets}} across taxonomy categories. Our main contributions are: \textbf{(i)} We present the first comprehensive survey on knowledge distillation for vision-language models, providing a structured overview of methods, training objectives, and datasets (\textit{who did what}) along with a comparative analysis of performance profiles, empirical trends, and trade-offs (\textit{what works best and when}).
\textbf{(ii)} We propose a multi-view taxonomy that organizes VLM distillation along orthogonal axes, enabling practitioners to locate, compare, and select approaches suited to their specific settings. \textbf{(iii)} We identify open challenges and future directions that we hope will guide subsequent research in KD for VLMs.





\section{Background}
\label{sec:background}
 
\subsection{Vision-Language Models}
\label{sec:bg-vlm}
 
A vision-language model (VLM) integrates a visual encoder with an autoregressive language model to enable tasks that require joint visual-linguistic understanding. The dominant architecture follows an encoder-projector-LLM pipeline: a visual encoder $f_v$ extracts patch-level representations from an input image $x_v$, a learned projection $W_{\text{proj}}$ maps these representations into the language model's embedding space as visual tokens $z_v$:
\begin{equation}
z_v = W_{\text{proj}} \cdot f_v(x_v) \in \mathbb{R}^{N_v \times d}
\label{eq:proj}
\end{equation}
where $N_v$ is the number of visual tokens and $d$ is the language embedding dimension. The projected tokens $z_v$ are concatenated with the text embeddings to form a mixed-modality input sequence. Given a text instruction $x_t$, a VLM generates a response $y = (y_1, \dots, y_L)$ autoregressively:
\begin{equation}
p(y \mid x_v, x_t) = \prod_{l=1}^{L} p(y_l \mid y_{<l}, z_v, x_t)
\label{eq:vlm}
\end{equation}
This architecture is shared across the majority of current VLMs, despite differences in encoder scale, projection design, and language backbone. It also underlies both full-scale models and distilled compressed variants~\cite{Wang2020MiniVLMAS, wang2023efficientvlm, Zhu2023MiniGPT4EV, Shu2024LLaVAMoDML}.

\subsection{Knowledge Distillation for VLMs}
\label{sec:bg-kd}
 
When knowledge distillation is applied to VLMs, distillation objective operates over the multimodally conditioned distributions defined in Eq.~\ref{eq:vlm}. Given a teacher VLM $\pi_T$ and a student VLM $\pi_S$, each with their own visual encoder and projection, the token-level distillation objective minimizes:
\begin{equation}
\! \mathcal{L}_{\text{distill}} \! = \! \sum_{l=1}^{L} D\bigg(\! \pi_T(\cdot \mid y_{<l}, z_v^T, x_t) \ \|\, \pi_S(\cdot \mid y_{<l}, z_v^S, x_t) \!\bigg)
\label{eq:vlm-kd}
\end{equation}
where $D$ is a divergence measure and $z_v^T$, $z_v^S$ are the teacher's and student's projected visual representations (Eq.~\ref{eq:proj}). A critical property of Eq.~\ref{eq:vlm-kd} is that teacher and student condition on \emph{different} visual evidence ($z_v^T \neq z_v^S$ in general), even for the same input image. This asymmetry, absent in text-only distillation, is the source of difficulties specific to the multimodal setting. We formalize this distinction by comparing Eq.~\ref{eq:vlm-kd} to its LLM counterpart in \textbf{Appendix~\ref{sec:connection}} and \textbf{derive the resulting open challenges in Section~\ref{sec:open_direction}.}

\begin{lrbox}{\vlmtaxbox}
\begin{forest}
  for tree={
    grow=east,
    draw, rounded corners=2pt,
    edge={linecol, thin},
    edge path={
      \noexpand\path [draw, \forestoption{edge}]
      (!u.east) -- +(6pt,0) |- (.west);
    },
    l sep=4.5mm,
    s sep=1mm,
    anchor=west,
    inner ysep=1.5pt, inner xsep=1.5pt,
  },
  empty node/.style={draw, circle, inner sep=1.5pt, fill=white, l=6mm},
  leaf/.style={fill=leafbg, inner sep=3pt, anchor=west},
  [{\rotatebox{90}{Knowledge Distillation for Vision-Language Models}},
    fill=axisbg, font=\bfseries\small, anchor=center,
    minimum width=8mm, minimum height=28mm,
    text centered, inner sep=3pt, s sep=5mm, l=14mm
    [{Structural\\Compatibility}, axis, s sep=2.6mm
      [{Cross-\\modal}, branch,
        [{\pbw{A Sentence Speaks~\cite{Huang2023ASS}, VLKD~\cite{Dai2022EnablingMG}, Distilling CLIP w/ Dual Guidance~\cite{DualguidanceCLIP}, Unsupervised KD via Local Repr.~\cite{UnsupervisedKDLocal}, TE-VLM~\cite{liang2025tevlm}, GLaD~\cite{guo2025glad}, FD-VLA~\cite{zhao2026fdvla}, OV-OD~\cite{rasheed2022bridging}, VLV \cite{zhang2025vision}, LVLM2P~\cite{lee2025sample}, Prompt-stable KD~\citep{MALLA2026108885}, VLM-KD-IQA~\citep{hou2025visuallanguagemodelknowledgedistillation}, FLARE~\citep{xie2026flarelearningfutureawarelatent}, DAIT~\citep{he2026daitdistillationvisionlanguagemodels}, HieRD~\cite{le2026hierd},
LaViD~\cite{liang2026large},
UCMKD~\cite{tran2026crossmodal}, SF-CLIP~\cite{11461615} }}, leaf]]
      [{Cross-\\architecture}, branch,
        [{\pbw{TinyViT~\cite{Wu2022TinyViTFP}, MobileCLIP~\cite{AnasosaluVasu2023MobileCLIPFI}, IncCLIP~\cite{yan2022generative}, LLaVA-MoD~\cite{Shu2024LLaVAMoDML}, MiniVLM~\cite{Wang2020MiniVLMAS}, VL2Lite~\cite{vl2lite}, CustomKD~\cite{lee2025customkd}, EfficientVLM~\cite{wang2023efficientvlm}, CIFD~\cite{saidutta2024cifd}, RLDG~\cite{xu2024rldg}, VITA-VLA~\cite{dong2025vita}, RPD~\cite{julg2025refined}, Clip4Retrofit \cite{zhong2025clip4retrofit}, OPTIMA \cite{liang2023module}, LinMU~\citep{wang2026linmumultimodalunderstandinglinear}, ProDistill~\citep{11461281}, Drive-KD~\citep{lian2026drivekdmultiteacherdistillationvlms}}}, leaf]]
      [{Isomorphic}, branch,
        [{\pbw{LLaVA-KD~\cite{cai2025llava}, VLsI~\cite{Lee_2025_CVPR}, MASSV~\cite{Ganesan2025MASSVMA}, Select \& Distill~\cite{yu2024select}, Collaborative Training~\cite{lu2024collaborative}, CLIP-KD~\cite{yang2024clip}, TinyCLIP~\cite{wu2023tinyclip}, CLIP-CID~\cite{yang2025clip}, CLIP-Embed-KD~\cite{nair2024clip}, PromptKD~\cite{li2024promptkd}, PLD~\cite{xiao2025self}, FT-NCFM~\cite{chen2025ft}, DualVLA~\cite{fang2025dualvla}, ViLD~\cite{gu2021open}, HierKD~\cite{ma2022open}, DK-DETR~\cite{li2023distilling}, HD-OVD~\cite{fu2025hierarchical}, CAKE~\cite{ma2025cake}, DIME-FM~\cite{sun2023dime}, CLIPPING~\cite{CLIPPING}, Online ICD~\citep{kang2026onlineincontextdistillationlowresource}, Switch-KD~\citep{sun2026switchkdvisualswitchknowledgedistillation}, GRACE~\citep{chen2026gated}, Hide-to-See~\citep{yu2026hideseereasoningprefixmasking}}}, leaf]]
    ]
    [{Teacher\\Accessibility}, axis, s sep=2.6mm
      [{Multi-teacher\\Distillation}, branch,
        [{\pbw{MoVE-KD~\cite{cao2025move}, MST-Distill~\cite{li2025mst}, AMMKD~\cite{li2025ammkd}, LongD-CLIP~\cite{duallongform}, KAID~\cite{kaid}, DualVLA~\cite{fang2025dualvla}, Drive-KD~\citep{lian2026drivekdmultiteacherdistillationvlms}}}, leaf]]
      [{Self-\\Distillation}, branch,
        [{\pbw{COSMOS~\cite{kim2025cosmos}, ALBEF~\cite{li2021align}, Masked Distillation~\cite{MaskedDistill}, MaskCLIP~\cite{dong2023maskclip}, FineCLIP~\cite{jing2024fineclip}, KDPL~\cite{mistretta2024improving}, PLD~\cite{xiao2025self}, MoLe-VLA~\cite{zhang2025mole}, CEED-VLA~\cite{song2025ceed}, CLIPSelf~\cite{wu2023clipself}, VL-PTM \cite{Kong2024MultimodalitySF}}}, leaf]]
      [{Black-box\\Distillation}, branch,
        [{\pbw{Visual Program Distillation~\cite{Hu2023VisualPD}, ShareGPT4V~\cite{chen2024sharegpt4v}, MiniGPT-4~\cite{Zhu2023MiniGPT4EV}, ALLaVA~\cite{chen2024allava}, PCoreSet~\cite{kang2025pcoreset}, CLIP-Embed-KD~\cite{nair2024clip}, RLDG~\cite{xu2024rldg}, HierKD~\cite{ma2022open}, OV-OD~\cite{rasheed2022bridging}, LVLM2P~\cite{lee2025sample}, Online ICD~\citep{kang2026onlineincontextdistillationlowresource}, Switch-KD~\citep{sun2026switchkdvisualswitchknowledgedistillation}, LaViD~\cite{liang2026large}}}, leaf]]
      [{White-box\\Distillation}, branch,
        [{\pbw{Layerwised Multimodal KD~\cite{WANG2024106272}, KD-VLP~\cite{Liu2021KDVLPIE}, CompoDistill~\cite{Kim2025CompoDistillAD}, Align-KD~\cite{Feng2024AlignKDDC}, VLsI~\cite{Lee_2025_CVPR}, EM-KD~\cite{Feng2025EMKDDE}, Wasserstein VLP~\cite{11178237}, TE-VLM~\cite{liang2025tevlm}, KAID~\cite{kaid}, FT-NCFM~\cite{chen2025ft}, GLaD~\cite{guo2025glad}, Shallow-$\pi$~\cite{jeon2026shallow}, BARON~\cite{wu2023aligning}, Geometric Distillation~\cite{lee20253d}, CLIP-TD \cite{wang2022clip}, DIDE~\cite{wang2022distilled}, CLIPPING~\cite{CLIPPING}, MoPD~\cite{chen2025mopd}, Prompt-stable KD~\citep{MALLA2026108885}, VLM-KD-IQA~\citep{hou2025visuallanguagemodelknowledgedistillation}, LinMU~\citep{wang2026linmumultimodalunderstandinglinear}, FLARE~\citep{xie2026flarelearningfutureawarelatent}, DAIT~\citep{he2026daitdistillationvisionlanguagemodels}, Hide-to-See~\citep{yu2026hideseereasoningprefixmasking}, ProDistill~\citep{11461281}, HieRD~\cite{le2026hierd},
GRACE~\cite{chen2026gated},
UCMKD~\cite{tran2026crossmodal}, SF-CLIP~\cite{11461615}}}, leaf]]
    ]
    [{Knowledge\\Type}, axis, s sep=2.6mm
      [{Relation-based}, branch, s sep=1.1mm
        [{Contrastive\\Distillation}, sub,
          [{\pb{MobileCLIP~\cite{AnasosaluVasu2023MobileCLIPFI}, PromptKD~\cite{li2024promptkd}, CLIP-CID~\cite{yang2025clip}, DiHT~\cite{Radenovic2023FilteringDA}, TinyCLIP~\cite{wu2023tinyclip}, A Sentence Speaks~\cite{Huang2023ASS}, Distilling CLIP w/ Dual Guidance~\cite{DualguidanceCLIP}, VLKD~\cite{Dai2022EnablingMG}, BARON~\cite{wu2023aligning}, CCKT-Det~\cite{zhang2025cyclic}, MMC-Det~\cite{xu2024exploring}, VLDadaptor~\cite{ke2024vldadaptor}, APD \cite{luo2024adversarial}, DCD \cite{rao2023dynamic}}}, leaf]]
        [{Similarity-based\\Distillation}, sub,
          [{\pb{CLIP-KD~\cite{yang2024clip}, TinyCLIP~\cite{wu2023tinyclip}, MobileCLIP~\cite{AnasosaluVasu2023MobileCLIPFI}, PromptKD~\cite{li2024promptkd}, CLIP-Embed-KD~\cite{nair2024clip}, DiHT~\cite{Radenovic2023FilteringDA}, ViLD~\cite{gu2021open}, DIME-FM~\cite{sun2023dime}, GRACE~\cite{chen2026gated}, Learning from Experts \cite{Sun2023LearningFE}, HieRD~\cite{le2026hierd}}} , leaf]]
      ]
      [{Feature-based}, branch, s sep=1.1mm
        [{Cross-modal\\Distillation}, sub,
          [{\pb{EM-KD~\cite{Feng2025EMKDDE}, Align-KD~\cite{Feng2024AlignKDDC}, Wasserstein VLP~\cite{11178237}, Multimodal Adaptive Distil.~\cite{Wang2022MultimodalAD}, Unsupervised KD via Local Repr.~\cite{UnsupervisedKDLocal}, TE-VLM~\cite{liang2025tevlm}, KAID~\cite{kaid}, FT-NCFM~\cite{chen2025ft}, GLaD~\cite{guo2025glad}, FD-VLA \cite{zhao2026fdvla}, VISTA~\cite{chen2026vista}, OmniReason~\cite{liu2025omnireason}, HierKD~\cite{ma2022open}, OADP~\cite{wang2023object}, LBP~\cite{li2024learning}, SKDF~\cite{ma2025skdf}, AME \cite{Cao2025AMEAM}, PartDistill~\cite{umam2024partdistill3dshapesegmentation}, VLScene~\cite{wang2025vlscene}, Geometric Distillation~\cite{lee20253d}, cViL \cite{gupta2022cvil}, Prompt-stable KD~\citep{MALLA2026108885}, VLM-KD-IQA~\citep{hou2025visuallanguagemodelknowledgedistillation}, FLARE~\citep{xie2026flarelearningfutureawarelatent}, DAIT~\citep{he2026daitdistillationvisionlanguagemodels}, HieRD~\cite{le2026hierd},
UCMKD~\cite{tran2026crossmodal}}}, leaf]]
        [{Attention\\Distillation}, sub,
          [{\pb{CompoDistill~\cite{Kim2025CompoDistillAD}, Align-KD~\cite{Feng2024AlignKDDC}, TinyCLIP~\cite{wu2023tinyclip}, AC$^2$-VLA~\cite{yu2026ac}, DeCLIP~\cite{wang2025declip}, DIDE~\cite{wang2022distilled}, DLIP~\cite{kuang2023dlip}, Drive-KD~\citep{lian2026drivekdmultiteacherdistillationvlms}}}, leaf]]
        [{Hidden-state\\Distillation}, sub,
          [{\pb{Layerwised Multimodal KD~\cite{WANG2024106272}, KD-VLP~\cite{Liu2021KDVLPIE}, Masked Distillation~\cite{MaskedDistill}, TinyViT~\cite{Wu2022TinyViTFP}, Compressing VL Models~\cite{Fang2021CompressingVM}, MiniVLM~\cite{Wang2020MiniVLMAS}, VITA-VLA~\cite{dong2025vita}, Shallow-$\pi$~\cite{jeon2026shallow}, CEED-VLA~\cite{song2025ceed}, CLIPSelf~\cite{wu2023clipself}, MaskCLIP~\cite{dong2023maskclip}, FineCLIP~\cite{jing2024fineclip}, LP-OVOD~\cite{pham2024lp}, VLM-OOD \cite{li2023distillingood}, Masters \cite{lee2025masking}, PracticalDG \cite{Chen2024PracticalDGPD}, DLIP~\cite{kuang2023dlip}, LinMU~\citep{wang2026linmumultimodalunderstandinglinear}, ProDistill~\citep{11461281}, Drive-KD~\citep{lian2026drivekdmultiteacherdistillationvlms}, SF-CLIP~\cite{11461615}}}, leaf]]
      ]
      [{Response-based}, branch, s sep=1.1mm
        [{Preference\\Distillation}, sub,
          [{\pb{LLaVA-MoD~\cite{Shu2024LLaVAMoDML}, mDPO~\cite{Wang2024mDPOCP}, EmbedTT \cite{He2025EmbeddingTT}, Silkie \cite{Li2023SilkiePD}}}, 
          leaf]]
        [{Sequence\\Distillation}, sub,
          [{\pb{MASSV~\cite{Ganesan2025MASSVMA}, VLM-KD~\cite{Zhang2024VLMKDKD}, Visual Program Distillation~\cite{Hu2023VisualPD}, RLDG~\cite{xu2024rldg}, FT-NCFM~\cite{chen2025ft}, DualVLA~\cite{fang2025dualvla}, RPD~\cite{julg2025refined}, RDT2~\cite{liu2026rdt2}, Online ICD~\citep{kang2026onlineincontextdistillationlowresource}, LAid~\cite{zhou2025towards}}}, leaf]]
        [{Logit\\Distillation}, sub,
          [{\pb{LLaVA-KD~\cite{cai2025llava}, VLsI~\cite{Lee_2025_CVPR}, MASSV~\cite{Ganesan2025MASSVMA}, Align-KD~\cite{Feng2024AlignKDDC}, GenRecal~\cite{Lee2025GenRecalGA}, EM-KD~\cite{Feng2025EMKDDE}, PromptKD~\cite{li2024promptkd}, KDPL~\cite{mistretta2024improving}, CLIP-KD~\cite{yang2024clip}, AMMKD~\cite{li2025ammkd}, VL2Lite~\cite{vl2lite}, VLM-KD~\cite{Zhang2024VLMKDKD}, DHO~\cite{Kang2025SimpleYE}, MoPD~\cite{chen2025mopd}, Switch-KD~\citep{sun2026switchkdvisualswitchknowledgedistillation}, Prompt-stable KD~\citep{MALLA2026108885}, VLM-KD-IQA~\citep{hou2025visuallanguagemodelknowledgedistillation}, Hide-to-See~\citep{yu2026hideseereasoningprefixmasking}, GRACE~\cite{chen2026gated},
LaViD~\cite{liang2026large},
UCMKD~\cite{tran2026crossmodal}}}, leaf]]
      ]
    ]
  ]
\end{forest}
\end{lrbox}
 

\begin{figure*}[t]
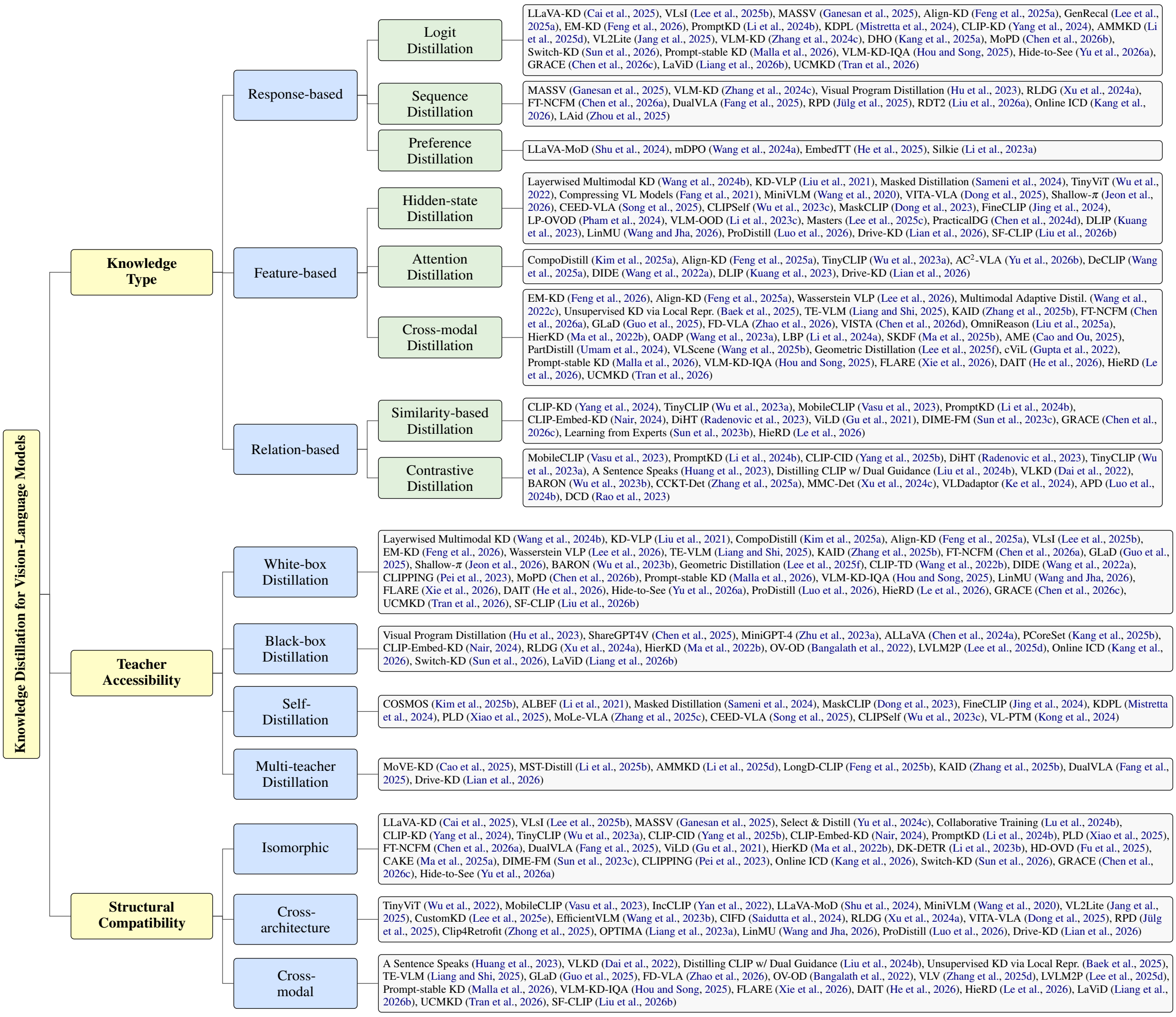

  \centering
  \adjustbox{max width=\textwidth, max height=0.65\textheight, keepaspectratio}{\usebox{\vlmtaxbox}}
  \caption{Taxonomy of VLM distillation methods.}
  \label{fig:taxonomy}
\end{figure*}

\section{A Taxonomy for Knowledge Distillation in Vision-Language Models}
\label{sec:taxonomy}

We organize VLM distillation methods along three orthogonal views, each addressing a distinct design question a practitioner faces when designing or selecting a distillation approach:
\begin{itemize}
    \item \textbf{Knowledge Type} asks: \textit{What does the student learn from the teacher?}
    \item \textbf{Teacher Accessibility} asks: \textit{What can be observed about the teacher?}
    \item \textbf{Structural Compatibility} asks: \textit{What must be bridged before distillation can proceed?}
\end{itemize}
While these axes co-constrain in practice--for instance, white-box access is required for feature distillation, and structural mismatches restrict baseline objective choices--co-constraint does not imply dependence. Two design axes remain independent if fixing a value along one does not uniquely dictate the choice on another. This independence holds across all axes: white-box isomorphic pairs admit logit, hidden-state, attention, or relation-based distillation, while black-box configurations support either sequence or preference transfer. Similarly, cross-architecture structures tolerate either black-box or white-box regimes. The axes are thus orthogonal, and they follow a natural design ordering in practice. The practitioner first assesses \emph{structural compatibility}: do teacher and student share a vocabulary, architecture, and modality pipeline? If not, a bridging mechanism must be designed before any distillation objective can be defined. Next, \emph{teacher accessibility} determines what knowledge signals are available, ranging from internal access to output-only observation, self-generated supervision, or aggregation across multiple teachers. This constrains which \emph{knowledge types} are feasible. The complete taxonomy is shown in Figure~\ref{fig:taxonomy}.

Moreover, to provide a clearer overview of the literature, we summarize several major branches of our taxonomy into \textbf{structured comparison tables of representative methods in Appendix~\ref{sec:structured_comparison}}. We now describe each view in detail.

\subsection{Knowledge Type}
\label{sec:tax-knowledge}

\begin{figure}
    \centering
    \includegraphics[width=1\linewidth]{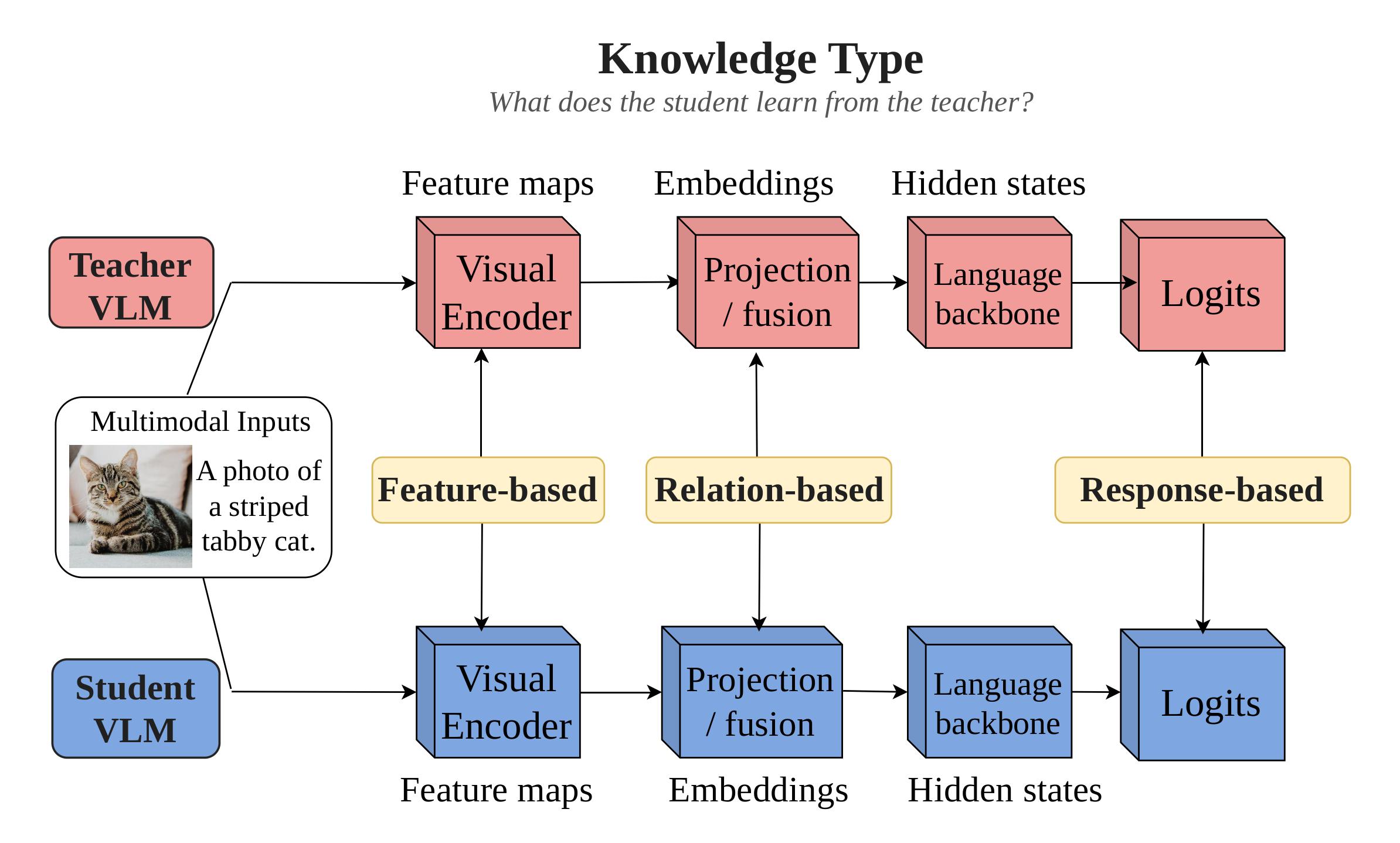}
    \caption{Knowledge type view of VLM distillation.}
    \label{fig:knowledge type}
\end{figure}

Knowledge type axis categorizes \emph{what} the student learns from the teacher. In VLMs, all teacher outputs are multimodally conditioned: the teacher's response to any text prefix depends on its visual representation. As illustrated in Figure~\ref{fig:knowledge type}, VLM distillation objective (Eq.~\ref{eq:vlm-kd}) can be instantiated in several ways depending on which aspect of teacher's behavior is transferred. 
 
\paragraph{Response-based Distillation.} Response-based methods distill the teacher's output-level behavior, varying in the granularity and form of the supervision signal. \textit{Logit distillation} directly minimizes the per-step divergence between teacher and student next-token distributions:
\begin{equation}
\mathcal{L}_{\text{logit}} =
\frac{1}{|y|}\sum_{t=1}^{|y|}
\mathrm{KL}\!\left(p_t^T \,\|\, p_t^S\right)
\label{eq:logit}
\end{equation}
where $p_t^T=p^T(y_t\mid y_{<t},v,q)$ and $p_t^S=p^S(y_t\mid y_{<t},v,q)$ denote the teacher and student output distributions conditioned on visual embedding $v$ and text prefix $q$. This preserves the teacher's full output distribution including uncertainty and ranked alternatives at each decoding step. \textit{Sequence distillation} replaces the soft distribution in Eq.~\ref{eq:logit} with discrete teacher-generated sequences $\hat{y} \sim p^T(\cdot \mid v, q)$, and trains the student with standard cross-entropy:
\begin{equation}
\mathcal{L}_{\text{seq}} =
  -\frac{1}{|\hat{y}|}\sum_{t=1}^{|\hat{y}|}
  \log p^S\!\bigl(\hat{y}_t \mid \hat{y}_{<t}, v, q\bigr)
\label{eq:seq}
\end{equation}
By materializing the teacher's knowledge as text, this objective discards distributional information but enables black-box distillation where only generated outputs are available. \textit{Preference distillation} casts the teacher as a reference policy and trains the student to distinguish preferred from dispreferred responses via the DPO objective~\cite{rafailov2023direct}:
\begin{equation}
\mathcal{L}_{\text{DPO}} \! = \! -\log\sigma\!\Bigl(
  \beta\log\!\tfrac{\pi_S(y_{w}\mid v,q)}{\pi_T(y_{w}\mid v,q)}
  -\beta\log\!\tfrac{\pi_S(y_{l}\mid v,q)}{\pi_T(y_{l}\mid v,q)}\Bigr)
\label{eq:dpo}
\end{equation}
where $y_{w}$ and $y_{l}$ are teacher-scored preferred and dispreferred responses for the same $(v,q)$ pair. This transfers the teacher's relative quality judgments rather than its token-level distributions.

\paragraph{Feature-based Distillation.}
Feature-based methods require white-box access and supervise the student's internal representations rather than its outputs. The cross-modal interface is the most important and uniquely VLM-specific target within this category. Three sub-types target different internal components: \textit{hidden-state distillation} enforces layer-to-layer alignment of representations across the visual encoder, projection, and language backbone; \textit{attention distillation} transfers the teacher's attention patterns, particularly cross-modal attention maps that encode which visual regions ground each text token; and \textit{cross-modal feature distillation} operates directly on the projection-layer representations where visual and linguistic information are fused, targeting the modality interface. Methods of this type have also been applied to segmentation tasks, where segmentation networks are trained to align their internal representations with pretrained VLM features \citep{ma2022openvocabularysemanticsegmentationfrozen, liang2023open, zhou2023zegclipadaptingclipzeroshot, ding2022decouplingzeroshotsemanticsegmentation}.

\paragraph{Relation-based Distillation.} Relation-based methods transfer the structural relationships among the teacher's embeddings rather than its individual predictions.
\textit{Similarity-based distillation} penalizes discrepancies in the teacher's $b\times b$ pairwise similarity matrix across a mini-batch of embeddings $\{h_i\}$:
\begin{equation}
\mathcal{L}_{\text{sim}} =
  \left\| S^T - S^S \right\|_F^2, \quad
  S_{ij} = \frac{h_i^\top h_j}{\|h_i\|\|h_j\|}
\label{eq:sim}
\end{equation}
This captures inter-sample relationships---which images are semantically close, which image-text pairs are well-aligned---that logit matching cannot express.
\textit{Contrastive distillation} goes further by training the student to reproduce the teacher's complete batch similarity distribution, capturing positive alignments and the near-miss structure among hard negatives rather than only the scalar similarity values. Objectives of both types have been applied beyond compression to transfer the relational structure of vision-language embedding spaces into segmentation networks~\citep{xu2022simplebaselineopenvocabularysemantic,
ma2022openvocabularysemanticsegmentationfrozen,
zhou2023zegclipadaptingclipzeroshot}.

\begin{figure}
    \centering
    \includegraphics[width=1\linewidth]{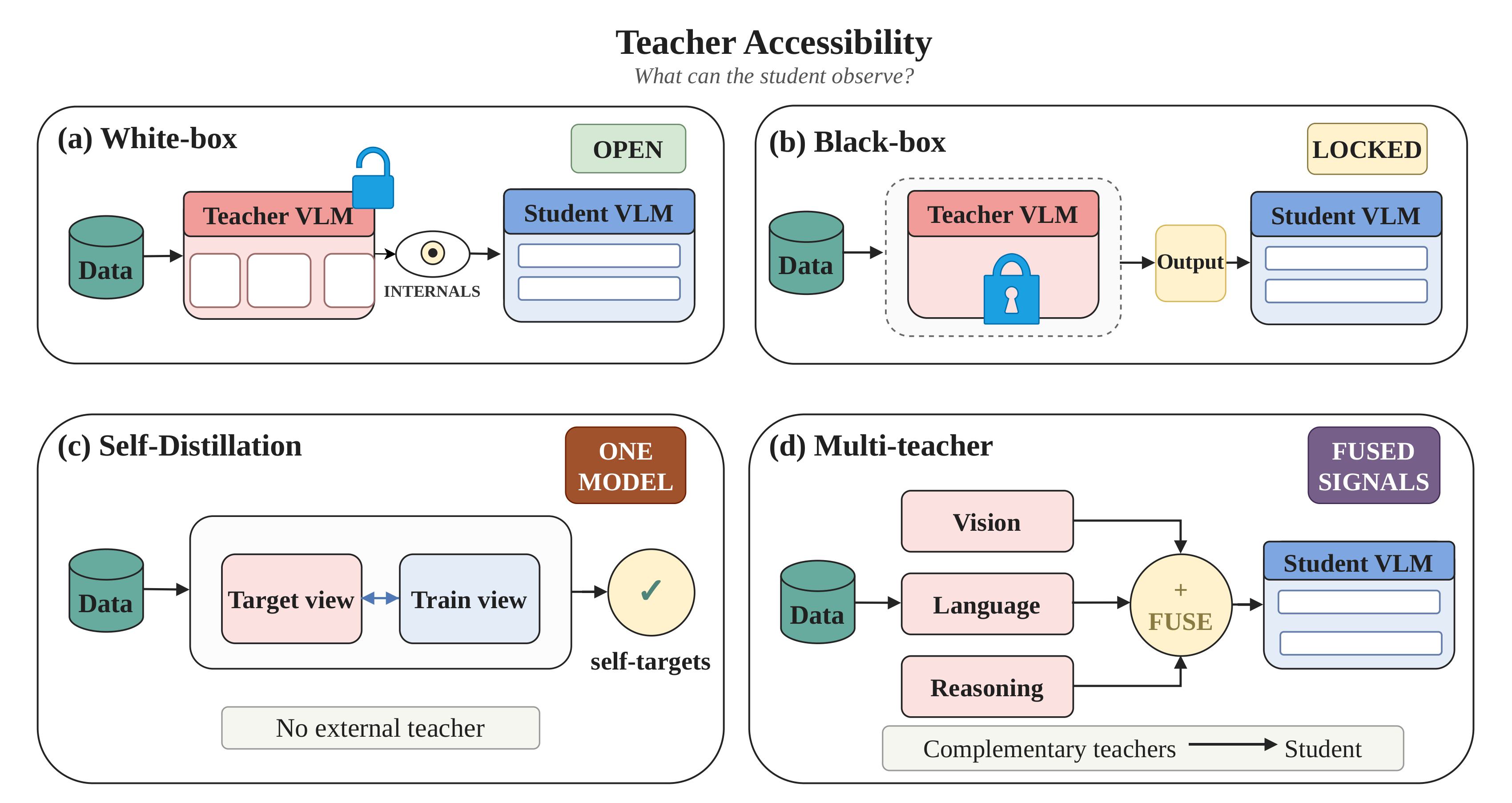}
    \caption{Teacher accessibility view of VLM distillation.}
    \label{fig:accessibility}
\end{figure}

\subsection{Teacher Accessibility}
\label{sec:tax-access}

The accessibility axis determines which knowledge signals are observable and thus constrains which knowledge types from Section~\ref{sec:tax-knowledge} are feasible (Figure~\ref{fig:accessibility}). \textit{White-box distillation} grants access to teacher's internal representations, including weights, hidden states, attention maps, and intermediate activations. Such access is required for feature-based and attention-based knowledge types. \textit{Black-box distillation} restricts student to the teacher's observable outputs, typically generated text. \textit{Self-distillation} uses no external teacher and instead derives supervision from the model's own alternative forward passes or cross-modal consistency constraints. \textit{Multi-teacher distillation} combines signals from multiple specialized teachers, each capturing a complementary aspect of visual or linguistic information. This regime requires coordinating heterogeneous supervision signals and managing capacity allocation across teachers.

\subsection{Structural Compatibility}
\label{sec:tax-structure}

\begin{figure}
    \centering
    \includegraphics[width=1\linewidth]{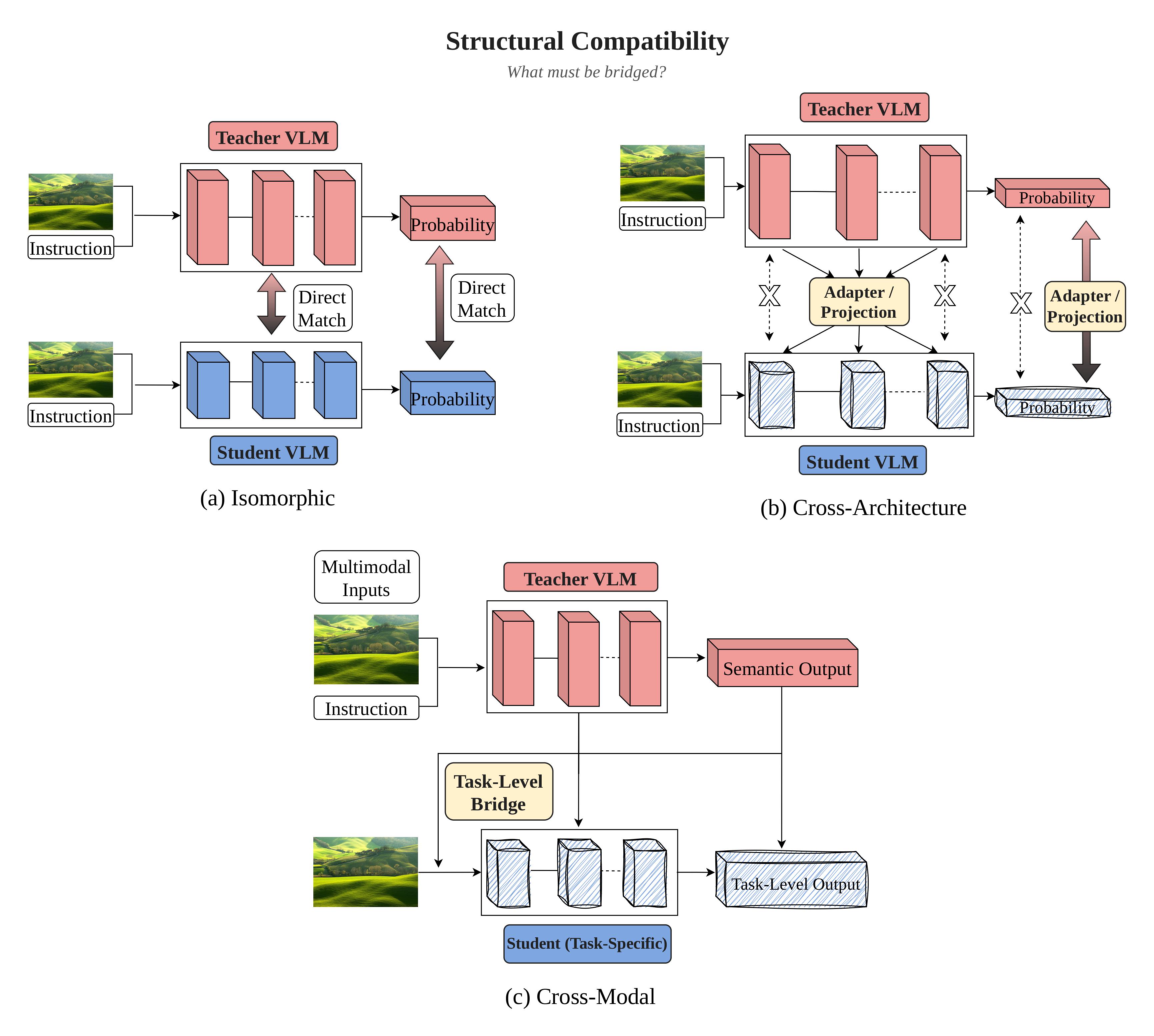}
    \caption{Structural compatibility view of VLM distillation.}
    \label{fig:structural compatibility}
\end{figure}

The structural compatibility axis characterizes what must be bridged before any distillation objective can be applied (Figure~\ref{fig:structural compatibility}). \textit{Isomorphic} pairs share the same vocabulary, architecture, and modality configuration, differing only in scale. No bridging is required: all knowledge types are directly applicable. \textit{Cross-architecture} pairs share the same input-output modality structure but differ in internal architecture of the visual encoder, the language backbone, or both. Feature-level alignment requires intermediate projection layers to bridge representational differences.
\textit{Cross-modal} pairs involve a VLM teacher that jointly processes vision and language, and a student that operates in a fundamentally different paradigm. This is the most extreme structural mismatch, where student lacks the architectural components needed to replicate teacher's cross-modal processing. Cross-modal knowledge transfer from VLMs to segmentation models has also been explored in both 2D and 3D settings \citep{ma2022openvocabularysemanticsegmentationfrozen, zhou2023zegclipadaptingclipzeroshot, xu2022simplebaselineopenvocabularysemantic, umam2024partdistill3dshapesegmentation}.

While this survey focuses on general VLM compression, our taxonomy also extends to task specific architectures. For example, \textbf{vision-language embedding models} (Appendix~\ref{app:embed}) mainly rely on relation based and contrastive distillation for global ranking, while \textbf{dense segmentation networks} (Appendix~\ref{app:seg}) and \textbf{open-vocabulary object detectors} (Appendix~\ref{app:ovd}) highlight the challenge of transferring global image text semantics to pixel or region level predictions and \textbf{vision-language-action models} (Appendix~\ref{app:vla}) leverage distillation to transfer privileged sensing, high-level reasoning into embodied agents. Together, these applications show how the same distillation principles adapt to different architectures and tasks.

\section{Distillation for Vision-Language Models}
\label{sec:vlm}
 
We next review how specific methods instantiate these dimensions. Along with a descriptive summary, we further examine the comparative performance trade-offs, empirical trends, and fragilities that govern these systems in Appendix \ref{sec:analytical}.
 
\subsection{Knowledge Types}
 
\subsubsection{Response-based Distillation.} 

\textit{Logit distillation.}
Switch-KD~\cite{sun2026switchkdvisualswitchknowledgedistillation} is a visual-switch distillation framework that unifies vision-language knowledge transfer within a shared text-probability space. LLaVA-KD~\cite{cai2025llava} extends Eq.~\eqref{eq:logit} with modality-separated KL terms over visual and language tokens (MDist) and a cosine similarity regulariser over the visual token self-correlation matrix (RDist). Align-KD~\cite{Feng2024AlignKDDC} replaces the forward KL with its reverse form $\mathrm{KL}(p^S \| p^T)$ to encourage mean-seeking optimisation, combined with an attention-map distillation term on the first decoder layer. VLsI~\cite{Lee_2025_CVPR} generalises to every intermediate layer by projecting hidden states into vocabulary space via lightweight verbaliser heads.
\\
\textit{Sequence distillation.}
By materializing the teacher's knowledge as discrete text, sequence distillation provides supervision for student models across a variety of applications, such as building self-distilled fine-tuning sets~\cite{Ganesan2025MASSVMA}, guiding action learning via hindsight relabeling~\cite{Sumers2023DistillingIV}, filtering valid candidate programs for reasoning~\cite{Hu2023VisualPD}, supplying sequence-level semantic supervision for vision encoders~\cite{Zhang2024VLMKDKD}, and dynamically generating sparse demonstrations to enhance student models via online in-context learning~\cite{kang2026onlineincontextdistillationlowresource}.
\\
\textit{Preference distillation.}
LLaVA-MoD~\cite{Shu2024LLaVAMoDML} applies Eq.~\eqref{eq:dpo} in a two-stage protocol: mimic distillation via KL logit matching is followed by preference distillation where the large MLLM serves as $\pi_T$. mDPO~\cite{Wang2024mDPOCP} prevents models from ignoring images in multimodal DPO by introducing an image-conditioned term and a reward anchor to maintain the chosen response's likelihood.

\subsubsection{Feature-based Distillation.}
 
\textit{Hidden-state distillation.} Providing internal representational supervision, this approach guides student models by enforcing layer-wise cross-component alignment~\cite{WANG2024106272}, grounding tokens via object-detection teachers~\cite{Liu2021KDVLPIE}, reconstructing masked regions with teacher hidden states~\cite{MaskedDistill,dong2023maskclip}, transferring semantics via soft labels~\cite{Wu2022TinyViTFP}, regressing on teacher states to build linear-complexity architectures~\cite{wang2026linmumultimodalunderstandinglinear}, and mapping student query features onto the representations of a text-to-image generative teacher for style-aware retrieval~\cite{11461615}.
\\
\textit{Attention distillation.} Explicitly transferring cross-modal attention patterns provides targeted supervision to resolve compositional reasoning failures via direct attention matching~\cite{Kim2025CompoDistillAD}, enable efficient mobile deployment through dynamic token selection~\cite{Feng2024AlignKDDC}, transfer sequential perception and reasoning for autonomous driving from multiple teachers~\cite{lian2026drivekdmultiteacherdistillationvlms}, and facilitate action-context-aware adaptive computation for low-latency robotics~\cite{yu2026ac}.
\\
\textit{Cross-modal feature distillation.} Direct alignment at the modality interface shapes student representations through mechanisms such as reweighting informative cross-modal signals~\cite{Feng2025EMKDDE,Wang2022MultimodalAD,liang2025tevlm}, matching joint distributions via optimal transport to capture global geometry~\cite{11178237}, and anchoring patch-level visual features for unsupervised local transfer~\cite{UnsupervisedKDLocal}.

\subsubsection{Relation-based Distillation.}

\textit{Similarity-based distillation.}
CLIP-KD~\cite{yang2024clip} proposes a Relation Distillation (RD) component that aligns pairwise image-text similarity distributions via KL divergence, and further combines it with Contrastive Representation Distillation (CRD) to treat instance pairs as positives and negatives for relational matching. COSMOS~\cite{kim2025cosmos} applies cross-modal self-distillation by aligning similarity distributions between global and local multi-modal crops through an EMA teacher, preserving cross-modal relational structure without external supervision.
\\
\textit{Contrastive distillation.} Instead of matching individual predictions, contrastive distillation preserves the teacher's cross-modal similarity geometry to provide relational supervision for student models across a variety of applications, such as matching batch-level image–text structures~\cite{AnasosaluVasu2023MobileCLIPFI,wu2023tinyclip,yang2025clip}, transferring fine-grained intra-sample visual token relationships via centered kernel alignment~\cite{chen2026gated}, enforcing relational consistency across different prompting contexts~\cite{li2024promptkd}, enhancing alignment quality through DiHT~\cite{Radenovic2023FilteringDA}, and adapting to specialized domains like generative transfer and structured human-body representations~\cite{Huang2023ASS,DualguidanceCLIP,Dai2022EnablingMG}.
 
\subsection{Accessibility}
 
\subsubsection{White-box Distillation}
\textit{Access to intermediate hidden states} is the most common form, supporting layerwise feature matching and compression via internal alignment. Layerwised Multimodal KD~\cite{WANG2024106272}, KD-VLP~\cite{Liu2021KDVLPIE}, Masked Distillation~\cite{MaskedDistill}, TinyViT~\cite{Wu2022TinyViTFP}, Compressing VL Models~\cite{Fang2021CompressingVM}, and MiniVLM~\cite{Wang2020MiniVLMAS} all supervise student with teacher activations from intermediate encoder or transformer layers, enabling component-level alignment, masked-feature reconstruction, attention-head supervision, or stage-wise layer-reduction distillation that cannot be recovered from outputs alone. 
\\
\textit{Access to attention weight matrices} enables explicit transfer of the teacher's internal reasoning patterns. CompoDistill~\cite{Kim2025CompoDistillAD} and Align-KD~\cite{Feng2024AlignKDDC} match teacher cross-attention or self-attention maps to preserve compositional grounding and spatial focus, while TinyCLIP~\cite{wu2023tinyclip} transfers the teacher's cross-modal affinity structure through similarity-matrix matching. 
\\
\textit{Access to cross-modal projection outputs} enables direct supervision of image–text alignment at the representation boundary through mechanisms such as matching teacher projection-layer embeddings~\cite{Feng2025EMKDDE,11178237,Wang2022MultimodalAD}, establishing patch-level correspondences~\cite{UnsupervisedKDLocal}, and exploiting richer internal signals like transfer entropy and hidden-state trajectories to dynamically guide knowledge transfer~\cite{liang2025tevlm,kaid}.
\\
\textit{Access to output logit distributions} remains the least structural but still richer than hard labels. LLaVA-KD~\cite{cai2025llava} and GenRecal~\cite{Lee2025GenRecalGA} distill next-token teacher distributions through token-level KL alignment, preserving uncertainty and ranked alternatives, though this requires the teacher to remain loaded during training for joint forward passes.

\subsubsection{Black-box Distillation}
 
Visual Program Distillation~\cite{Hu2023VisualPD} generates teacher's structured visual programs over a question corpus, and only these sequences serve as student supervision. ShareGPT4V~\cite{chen2024sharegpt4v} constructs a large-scale caption dataset by prompting GPT-4V for high-quality image descriptions, then uses these captions as sequence-level supervision targets for open-source VLM students. MiniGPT-4~\cite{Zhu2023MiniGPT4EV} and ALLaVA~\cite{chen2024allava} adopt the same approach, using GPT-3.5/GPT-4 generated instruction-response pairs as black-box supervision for instruction-following distillation.
 
\subsubsection{Self-Distillation}
 
COSMOS~\cite{kim2025cosmos} generates cross-modal supervision entirely from the model itself via bidirectional image-text consistency, and remarkably matches external-teacher distillation on VLP benchmarks at substantially lower training cost. Before this, ALBEF~\cite{li2021align} uses a momentum encoder as a self-distillation target to stabilise VLP contrastive learning, validating that alignment before cross-attention fusion prevents spurious correlations. MaskCLIP~\cite{dong2023maskclip} incorporates masked self-distillation into CLIP pretraining, transferring full-image representations to predictions from masked views. FineCLIP~\cite{jing2024fineclip} applies real-time self-distillation from global to regional CLIP features, complementary to the crop-level alignment of CLIPSelf~\cite{wu2023clipself}. In a related but prompt-centric direction, KDPL~\cite{mistretta2024improving} regularizes learned prompts against domain-specific overfitting by distilling consistency between teacher's prompted and unprompted predictions on a diverse unlabeled set.
 
\subsubsection{Multi-teacher Distillation}
 
MoVE-KD \cite{cao2025move} proposes a Mixture-of-LoRA-Experts student with a gating network that dynamically routes inputs to the expert specialised for each teacher encoder (CLIP, SAM, DINOv2). Extending the multi-teacher paradigm from visual encoders to task-specialised VLMs, MST-Distill \cite{li2025mst} employs multiple task-specialised VLM teachers with dynamic confidence-based weighting to capture complementary capabilities across reasoning, counting, spatial comprehension, and open-domain VQA. To avoid capacity fragmentation under multiple teachers, AMMKD \cite{li2025ammkd} applies curriculum-style adaptive weighting that down-weights teachers the student has already approached, directing limited capacity toward the most productive signal. In a more targeted dual-teacher setup, LongD-CLIP \cite{duallongform} uses specialised short-text and long-text CLIP teachers to address CLIP's short-text training bias while extending context length.

\subsection{Structural Compatibility}
\subsubsection{Isomorphic}
 
Isomorphic distillation compresses models within matched architectural families and vocabularies. In the generative domain, this enables direct scale reduction across identical LLaVA frameworks~\cite{cai2025llava,Ganesan2025MASSVMA} and fixed-family VLMs~\cite{yu2024select,lu2024collaborative}. GRACE~\cite{chen2026gated} advances this setting by unifying isomorphic transfer with quantization-aware training, allowing same-family students to preserve full-precision visual structures even under aggressive low-bit constraints. Similarly, scale-matched contrastive compression relies on standard CLIP ViTs that share the exact same text tokenization~\cite{yang2024clip,wu2023tinyclip,yang2025clip,nair2024clip,li2024promptkd,Radenovic2023FilteringDA}.


\subsubsection{Cross-Architecture}
 
Cross-architecture distillation transfers knowledge across diverse topologies through mechanisms such as establishing cross-scale recipes from deep to shallow ViTs~\cite{Wu2022TinyViTFP}, adapting ViT teachers into lightweight CNNs for mobile deployment~\cite{AnasosaluVasu2023MobileCLIPFI}, mitigating drift in continual learning via generative replay~\cite{yan2022generative}, distilling dense backbones into sparse Mixture-of-Experts~\cite{Shu2024LLaVAMoDML}, designing compact models with reduced multimodal components~\cite{Wang2020MiniVLMAS}, leveraging importance-based distillation for custom architectures~\cite{vl2lite,lee2025customkd}, reducing transformer layers~\cite{Fang2021CompressingVM}, and preserving key information across architectural boundaries using rate–distortion modules~\cite{saidutta2024cifd}.
 
\subsubsection{Cross-Modal}

Knowledge transfer across fundamentally different architectural boundaries allows students to inherit semantic grounding without shared structures~\cite{xue2022modality}, facilitating applications like adapting multimodal representations into unimodal visual students~\cite{Huang2023ASS}, shifting from discriminative to generative models~\cite{Dai2022EnablingMG}, specializing visual encoders for domain-specific body understanding~\cite{DualguidanceCLIP}, and employing trainable intermediate teachers to adaptively filter and transfer frozen VLM representations into lightweight classifiers for fine-grained categorization~\cite{he2026daitdistillationvisionlanguagemodels}.
Adapting to specialized domains (detailed in Appendix \ref{app:vla} -- \ref{app:ovd}), this paradigm transfers image-level semantics to region proposals for open-vocabulary object detection \cite{gu2021open,rasheed2022bridging}, extracting dense pseudo-labels for segmentation \cite{zhou2022extractfreedenselabels,zhou2023zegclipadaptingclipzeroshot}, distilling RL trajectories and 3D geometric priors into vision-language-action models \cite{xu2024rldg,guo2025glad}, and leveraging MLLM judges to supervise lightweight embedding models \cite{li2026qwen3vlembeddingqwen3vlrerankerunifiedframework,gu2025unimev2mllmasajudgeuniversalmultimodal}.

\section{Open Challenges and Future Directions}
\label{sec:open_direction}
While VLM distillation is expanding rapidly, critical bottlenecks still limit current VLM compression paradigms. As analyzed in Appendix~\ref{sec:connection}, VLM distillation inherits the LLM objective but breaks its key property that teacher and student condition on exactly the same input: each model produces its own visual representation, so $z_v^T \neq z_v^S$ in general. Building on the structural consequences derived in Appendix~\ref{sec:vlm-challenges}, we identify four open challenges, each of which outlines a key future direction for the field.

\paragraph{Unified Cross-Modal Distillation Objectives.}
The structural difficulties formalized in Appendix~\ref{sec:vlm-challenges} are currently handled by method-specific loss terms derived independently, such as LLaVA-KD~\citep{cai2025llava} (introducing visual token self-correlation regularizers with a modality-separated KL term), Align-KD~\citep{Feng2024AlignKDDC} (targeting decoder attention maps), or EM-KD~\citep{Feng2025EMKDDE} (reweighting tokens). Whether these components reinforce or destructively interfere when composed on the joint space remains unknown. Framing VLM distillation as a structured alignment problem over the joint visual-linguistic token space could replace ad hoc objective design with a more principled framework.

\paragraph{Tokenization Heterogeneity Across Modalities.}
Cross-tokenizer distillation is well studied in LLMs, which handle vocabulary mismatch via embedding distribution alignment. The VLM setting compounds this problem because the teacher and student can simultaneously differ in text vocabulary, visual patch size, and visual token count $N_v$. GenRecal~\citep{Lee2025GenRecalGA} remains the only method explicitly addressing mismatched text vocabularies, but it omits the visual tokenization dimension; no existing method resolves this dual boundary mismatch jointly.

\paragraph{Cross-Modal Transfer Under Black-Box Access.}
The feature-based methods that most effectively transfer visual grounding require white-box access: EM-KD~\citep{Feng2025EMKDDE} addresses the cross-modal credit-assignment problem by reweighting cross-modal supervision toward linguistically attended visual tokens. This challenge becomes highly acute under black-box access to frontier APIs, where access is restricted to sequence-level transfer via teacher-generated text~\citep{chen2024sharegpt4v, Hu2023VisualPD}, discarding internal distributional geometry and leaving grounding only implicit. Recovering cross-modal structural signals from output sequences alone—inferring which image regions ground which text tokens without observing internal attention layers—is an information-theoretically nontrivial inversion problem that requires entirely new objective designs, but would enable distillation from proprietary multimodal models.

\paragraph{Adaptation to Evolving Architectures.}
The overwhelming majority of surveyed approaches assume an encoder-projector-LLM pipeline where the projection layer $W_{\text{proj}}$ serves as a localized cross-modal distillation target. This assumption breaks down for at least three emerging architectural paradigms:
\begin{itemize}
    \item \textbf{Native Multimodal Architectures:} Fusing vision and language without a discrete projection stage eliminates the primary supervision target of hidden feature distillation methods, making layer-to-layer alignment strategies ill-defined when the interface is distributed across interleaved attention layers.
    \item \textbf{Mixture-of-Experts (MoE) VLMs:} Models with dynamic per-token routing invalidate fixed layer correspondence assumptions, as the expert activated in the teacher does not necessarily map to a fixed layer in the student, rendering hidden-state matching ambiguous.
    \item \textbf{Variable-Length Contexts:} Multi-modal models for video or 3D inputs violate the fixed-$N_v$ assumption. As the number of visual tokens varies dynamically across inputs, the cross-modal credit-assignment problem becomes highly fluid and can no longer be resolved by static spatial reweighting vectors.
\end{itemize}
Distillation objectives must therefore extend to architectures in which the cross-modal interface is distributed rather than localized.

\section{Conclusion} \label{sec:conclusion}
This paper has presented the first dedicated survey of knowledge distillation for vision-language models. The multi-view taxonomy proposed in this work organizes VLM distillation methods along knowledge type, teacher accessibility, and structural compatibility perspectives, accompanied by a systematic compilation of training and evaluation datasets across VLM distillation settings. Our survey reveals that addressing VLM distillation goes beyond adapting text-only objectives: it requires unified cross-modal alignment, structural bridging across heterogeneous tokenizers, and evaluation protocols that measure grounding fidelity rather than aggregate accuracy. We hope this survey provides a structured reference and a solid foundation for future research on KD for VLMs.

\section*{Limitations}
While this survey provides the first dedicated taxonomy for knowledge distillation in vision-language models, it has limitations. Distillation methods for video-language and 3D vision-language models may not be fully represented. Due to the rapid development of the field, the proposed taxonomy will require timely updates to incorporate new methods and paradigms. We hope that this survey serves as a foundation for both methodological and empirical advances in VLM distillation.

\section*{Acknowledgments}

Trung Le was supported by the Air Force Office of Scientific
Research under award number FA2386-25-1-4023 and the
ARC Discovery Project grant DP250100262. Thien Huu Nguyen was partially supported by NSF Grant \#2239570. The views and conclusions contained herein are those of the authors and should not be interpreted as necessarily representing the official policies, either expressed or implied, of ODNI, IARPA, or the U.S. Government.

\bibliography{custom}

\clearpage

\appendix

\newpage
\section{Connection Between KD for LLMs and VLMs}
\label{sec:connection}
 
This appendix reviews the LLM distillation framework that VLM distillation inherits, then identifies how the objective changes once the visual modality is introduced.
 
\subsection{LLM Distillation Objective}
\label{sec:llm-kd-objective}
 
Knowledge distillation~\citep{hinton2015distilling} trains a compact student to approximate a stronger teacher using supervision signals richer than hard labels: output distributions, generated sequences, intermediate hidden states, attention patterns, or preference rankings. These knowledge types, together with the level of access to the teacher (white-box vs.\ black-box~\citep{yang2025survey}) and structural constraints such as cross-tokenizer alignment~\citep{zhang2024dual, hoang2026mcw}, define the main design axes of distillation methods. For autoregressive LLMs, the standard objective~\citep{hinton2015distilling, kim2016sequence} minimizes a per-token divergence over a sequence $x$:
\begin{equation}
\mathcal{L}_{\text{distill}}^{\text{LLM}} = \sum_{t=1}^{|x|} D\!\left(\pi_T(\cdot \mid x_{<t}) \,\|\, \pi_S(\cdot \mid x_{<t})\right)
\label{eq:token-kd}
\end{equation}
The divergence $D$ has been instantiated as forward KL~\citep{hinton2015distilling, kim2016sequence}, reverse KL~\citep{gu2023minillm, wu2025rethinking}, Jensen-Shannon divergence~\citep{wen2023f, agarwal2024policy}, skewed variants~\citep{ko2024distillm}, and Wasserstein distances~\citep{cui2024sinkhorn}. The context $x_{<t}$ may be drawn from teacher generations (off-policy) or the student's own outputs (on-policy)~\citep{agarwal2024policy}. These text-only methods are now well surveyed~\citep{xu2024survey, yang2025survey, fang2026knowledge}. A key property of Eq.~\ref{eq:token-kd} is that both teacher and student condition on exactly the same input: the text prefix $x_{<t}$.
 
\subsection{How VLM Distillation Differs from LLM Distillation}
\label{sec:vlm-challenges}
Comparing the VLM distillation objective (Eq.~\ref{eq:vlm-kd}, Section~\ref{sec:bg-kd}) to its LLM counterpart (Eq.~\ref{eq:token-kd}) reveals a fundamental difference: the conditioning no longer matches. In the LLM case, both models see the same text prefix $x_{<t}$. In the VLM case, each model produces its own visual representation through a separate encoder $f_v$ and projection $W_{\text{proj}}$, so $z_v^T \neq z_v^S$ in general. Teacher and student therefore see different visual evidence even for the same input image. This asymmetry is the source of three structural differences absent in text-only distillation.
 
\paragraph{Visual grounding dependency.}
Because the teacher's token distribution depends on $z_v^T$, a student whose $z_v^S$ is weaker or differently structured cannot match the teacher's outputs regardless of the language backbone's capacity. Minimizing Eq.~\ref{eq:vlm-kd} directly does not correct a poor $z_v^S$; the visual encoder and projection must be explicitly supervised to reduce the gap between $z_v^T$ and $z_v^S$.
 
\paragraph{Unsupervised modality interface.}
The projection $W_{\text{proj}}$ and the self-attention layers where visual and text tokens interact are the most VLM-specific components, yet Eq.~\ref{eq:vlm-kd} supervises only the final output distribution and provides no gradient signal targeted at these components. Hidden-state matching treats all layers uniformly without distinguishing cross-modal coupling from unimodal processing. This gap motivates cross-modal feature distillation as a distinct knowledge type.
 
\paragraph{Cross-modal credit assignment.}
Eq.~\ref{eq:vlm-kd} sums over $L$ language tokens, but the visual evidence supporting each token is spread across $N_v$ visual tokens, where typically $N_v \gg L$. Uniform matching over visual positions is therefore dominated by low-information tokens (background, redundant patches) rather than the sparse regions that actually determine generation quality.
 
These three structural differences underlie the open challenges and future directions discussed in Section~\ref{sec:open_direction}.



\section{Literature Survey Methodology}
\label{sec:collection-method}
To guarantee a systematic review, we established a paper collection and filtering protocol. This protocol outlines our search infrastructure, query expressions, venue constraints, and explicit eligibility criteria. 

\subsection{Search Architecture and Query Expressions}
We systematically queried five primary indexing databases (the ACL Anthology, arXiv, Semantic Scholar, IEEE Xplore, and the ACM Digital Library). The search queries targeted titles, abstracts, and keywords with the following core search strings—applied both individually and in combination to cover the full breadth of the field:

\begin{itemize}
    \raggedright
    \item \texttt{"knowledge distillation"}, \texttt{"KD"}, \texttt{"affinity mimicking"}, \texttt{"representation transfer"}
    \item \texttt{"vision-language model"}, \texttt{"VLM"}, \texttt{"multimodal LLM"}, \texttt{"CLIP"}, \texttt{"vision-language-action"}, \texttt{"VLA"}
    \item \texttt{"compression"}, \texttt{"alignment"}, \texttt{"efficient"}, \texttt{"open-vocabulary"}
\end{itemize}

\subsection{Venue Scope and Temporal Boundaries}
Our curation pipeline spanned top-tier peer-reviewed venues, restricted to papers published between \textbf{January 2020 and June 2026}:
\begin{itemize}
    \item Natural Language Processing: ACL, EMNLP, NAACL, COLING.
    \item Machine Learning \& AI: NeurIPS, ICLR, ICML, AAAI.
    \item Computer Vision \& Multimedia: CVPR, ICCV, ECCV, ACM MM, ICASSP, SIGIR.
    \item Core Journals: IEEE TPAMI, IJCV, JMLR, and various IEEE Transactions.
\end{itemize}
Non-peer-reviewed preprints from arXiv within this timeline were included to preserve coverage of urgent, recent work not yet appearing in archival proceedings.

\subsection{Inclusion and Exclusion Criteria}
Candidate papers were passed through strict eligibility filters:
\begin{itemize}
    \item \textbf{Inclusion Criteria:} We included papers whose primary contribution involves the knowledge distillation of or from a model that jointly processes vision and language inputs. 
    \item \textbf{Exclusion Criteria:} We excluded papers whose use of distillation is incidental (e.g., distillation as a minor training trick within a broader multimodal system). 
\end{itemize}
\subsection{Quantitative Distribution and Trajectory}
Our protocol yielded a final pool of \textbf{124 distinct papers}. The chronological distribution of these selected works reveals an exponential growth curve that mirrors the macroeconomic shifts in multimodal AI research (Table~\ref{tab:survey_distribution}).

\begin{table}[ht]

\centering
\small
\begin{tabular}{lcc}
\toprule
\textbf{Time Frame} & \textbf{Paper Count} & \textbf{Percentage (\%)} \\
\midrule
2020 -- 2021 & 5 & 4.0\% \\
2022 -- 2023 & 29 & 23.4\% \\
2024 -- June 2026 & 90 & 72.6\% \\
\midrule
\textbf{Total} & \textbf{124} & \textbf{100.0\%} \\
\bottomrule
\end{tabular}
\caption{Chronological distribution of the surveyed VLM distillation papers.} 
\label{tab:survey_distribution}
\end{table}

This distribution directly reflects the growth trajectory of the field: VLM distillation emerged as a research area only after the widespread release of CLIP (2021) and large instruction-tuned VLMs, and has accelerated sharply since 2024, driven by the deployment of billion-parameter multimodal models.
\section{Comparative Analysis}
\label{sec:analytical}
To complement the categorical descriptions in Section \ref{sec:vlm}, this section provides a critical comparison of empirical trends, trade-offs, and fragilities across representative state-of-the-art works. Performance benchmarks are systematized across the four primary VLM distillation settings to analyze when specific paradigms are preferable.

\paragraph{Generative VLM Distillation.}
Across recent generative VLM distillation work, a consistent convergence toward combining logit-level supervision with cross-modal feature distillation at the projection layer has emerged (Table~\ref{tab:gen_vlm_res}). This convergence reflects a structural insight: logit distillation alone cannot compensate for a weak visual encoder because the teacher and student condition on different visual evidence (as formalized in Appendix \ref{sec:vlm-challenges}). Methods that address this grounding gap explicitly by supervising the cross-modal interface consistently outperform those relying on a single objective. 

\begin{table*}[ht]
\centering
\small
\setlength{\tabcolsep}{12pt}
\begin{tabular}{llccccc}
\toprule
\textbf{Method} & \textbf{Distillation Type} & \textbf{MMB} & \textbf{VQA} & \textbf{GQA} & \textbf{POPE} & \textbf{TVQA} \\
\midrule
MoVE-KD (7B) & Multi-teacher + Feature & 67.4 & 79.9 & 63.9 & 86.3 & 59.6 \\
MoVE-KD (1.4B) & Multi-teacher + Feature & 48.8 & 73.8 & 57.7 & 86.1 & 44.3 \\
LLaVA-MoD (1.8B) & Logit + Preference & 66.3 & 75.8 & 58.7 & 87.0 & 58.5 \\
LLaVA-KD (1.5B) & Logit + Feature & 71.0 & 80.3 & 62.5 & 86.7 & 59.7 \\
LLaVA-KD (0.5B) & Logit + Feature & 61.3 & 77.7 & 59.8 & 86.4 & 52.0 \\
Switch-KD (1.5B) & Logit + Feature & 71.4 & 81.4 & 63.9 & 86.8 & 60.3 \\
Switch-KD (0.5B) & Logit + Feature & 63.5 & 79.6 & 61.6 & 87.3 & 52.3 \\
\bottomrule
\end{tabular}
\caption{Generative VLM Distillation benchmarks across representative language backbones.}
\label{tab:gen_vlm_res}
\end{table*}

As shown in Table~\ref{tab:gen_vlm_res}, LLaVA-KD (1.5B) and Switch-KD (1.5B) -- both combining logit and cross-modal feature distillation -- outperform LLaVA-MoD (1.8B) on MMB and GQA at comparable model sizes, indicating stronger visual grounding and instruction-following in the distilled student. Recent formulations like Switch-KD advance this strategy by unifying cross-modal supervision within a shared text-probability space. When paired preference data is available, preference distillation is particularly useful for hallucination-sensitive applications, as demonstrated by LLaVA-MoD achieving a strong POPE score. However, such comparisons remain confounded by architecture, backbone, and training data variations. Under aggressive compression, trends suggest that adaptive balancing of distillation components becomes critical for smaller student regimes.

\paragraph{Contrastive VLM Distillation.}
A field-wide shift from similarity-based toward contrastive distillation has occurred in CLIP compression (Table~\ref{tab:cont_vlm_res}). This shift is driven by a fundamental property of CLIP's downstream utility: zero-shot classification and retrieval depend strictly on inter-sample relational structure rather than absolute embedding magnitudes, which contrastive distillation preserves explicitly. 

\begin{table*}[ht]
\centering
\small
\setlength{\tabcolsep}{14pt}
\begin{tabular}{llcccc}
\toprule
\textbf{Method} & \textbf{Distillation Type} & \textbf{Params} & \textbf{IN} & \textbf{Flickr} & \textbf{COCO} \\
\midrule
TinyCLIP-40M & Attention + Similarity & 85.2M & 59.8 & 59.1 & 33.5 \\
TinyCLIP-61M & Attention + Similarity & 115.4M & 62.4 & 62.6 & 36.5 \\
MobileCLIP-S0 & Contrastive & 53.8M & 67.8 & 67.7 & 40.4 \\
MobileCLIP-S1 & Contrastive & 84.9M & 72.6 & 71.0 & 44.0 \\
MobileCLIP-S2 & Contrastive & 99.1M & 74.4 & 73.4 & 45.4 \\
MobileCLIP2-S0 & Contrastive & 74.8M & 71.5 & 69.2 & 43.7 \\
MobileCLIP2-S2 & Contrastive & 99.1M & 77.2 & 74.8 & 48.8 \\
MobileCLIP2-B & Contrastive & 149.7M & 79.4 & 76.5 & 49.9 \\
\bottomrule
\end{tabular}
\caption{Contrastive VLM Distillation benchmarks on ImageNet validation and text-to-image retrieval.}
\label{tab:cont_vlm_res}
\end{table*}

In Table~\ref{tab:cont_vlm_res}, MobileCLIP2-S0 (74.8M parameters) achieves 71.5 on ImageNet and 43.7 on COCO T$\rightarrow$I, outperforming TinyCLIP-61M (115.4M parameters). This comparison suggests that objective design can outweigh raw parameter counts, though the result remains partially confounded by MobileCLIP2's utilization of stronger teachers and higher-quality training data. Overall, contrastive distillation establishes a robust default for CLIP-style compression when preserving zero-shot classification and cross-modal retrieval mechanics.

\paragraph{Open-Vocabulary Object Detection.}
The literature undergoes a measurable progression in transfer granularity: image-level transfer (ViLD) $\rightarrow$ bag-of-regions (BARON) $\rightarrow$ region-level feature distillation (CORA+) $\rightarrow$ cyclic contrastive transfer (CCKT-Det++). This trajectory is driven by a fundamental mismatch: CLIP models are trained on global image-text pairs and their features are not natively localizable, making image-level transfer increasingly lossy since object detection requires fine-grained region discrimination. 

\begin{table*}[ht]
\centering
\small
\setlength{\tabcolsep}{22pt}
\begin{tabular}{llcc}
\toprule
\textbf{Method} & \textbf{Distillation Type} & \textbf{OV-COCO AP}$^{\mathbf{50}}_{\mathbf{N}}$ & \textbf{OV-COCO AP}$^{\mathbf{50}}$ \\
\midrule
ViLD & Feature & 27.6 & 51.3 \\
BARON & Contrastive & 34.0 & 53.5 \\
CORA & Feature & 35.1 & 35.4 \\
CORA+ & Feature & 41.7 & 43.8 \\
CCKT-Det & Contrastive & 38.0 & 35.0 \\
CCKT-Det++ & Contrastive & 45.3 & 46.9 \\
CCKT-Det++$_{\text{Swin}}$ & Contrastive & 46.0 & 46.2 \\
\bottomrule
\end{tabular}
\caption{Open-Vocabulary Object Detection results on novel ($\text{AP}^{50}_{N}$) and base classes.}
\label{tab:ovd_res}
\end{table*}

Each architectural shift addresses this localization gap at a finer granularity, but Table~\ref{tab:ovd_res} also reveals a clear trade-off: CCKT-Det++$_{\text{Swin}}$ substantially improves novel-category accuracy ($\text{AP}^{50}_{N} = 46.0$), while ViLD retains higher overall base accuracy ($\text{AP}^{50} = 51.3$). This suggests that finer-grained contrastive transfer is preferable for open-vocabulary generalization, whereas coarser image-level transfer may better preserve overall base detection balance.

\paragraph{Vision-Language Embedding Distillation.}
Under a unified B3-Qwen2-2B teacher and FastVLM-0.5B student baseline (Table~\ref{tab:embed_res}), relational and contrastive objectives like RKD and CKD lead on classification tasks. This indicates they better preserve the global semantic structure necessary for recognition tasks where inter-sample relationships matter most. 

\begin{table*}[ht]
\centering
\small
\setlength{\tabcolsep}{3pt}
\begin{tabular}{llcccccccc}
\toprule
\textbf{Method} & \textbf{Distillation Type} & \textbf{ImageNet} & \textbf{N24News} & \textbf{VOC2007} & \textbf{CLS Avg} & \textbf{OK-VQA} & \textbf{DocVQA} & \textbf{I-VQA} & \textbf{VQA Avg} \\
\midrule
MSE & Feature-based & 52.90 & 70.17 & 78.03 & 64.92 & 52.63 & 74.20 & 34.03 & 51.45 \\
RKD & Similarity-based & 53.73 & 70.40 & 79.80 & 66.17 & 51.13 & 73.93 & 35.10 & 51.32 \\
CKD & Contrastive & 53.13 & 70.47 & 78.47 & 66.01 & 51.87 & 74.83 & 35.00 & 51.38 \\
EMO & Sim. + Feature & 52.60 & 68.27 & 80.03 & 63.84 & 51.03 & 73.30 & 34.03 & 50.66 \\
EM-KD & Logit + Feature & 53.20 & 67.23 & 78.23 & 64.24 & 51.17 & 77.17 & 36.80 & 51.56 \\
\bottomrule
\end{tabular}
\caption{Vision-Language Embedding Model Distillation performance profiles under a unified baseline.}
\label{tab:embed_res}
\end{table*}

In contrast, logit combined with cross-modal feature distillation (EM-KD) leads on VQA tasks, reflecting stronger transfer of fine-grained reasoning tied directly to visual token supervision. Notably, standard MSE-based pointwise feature alignment achieves the highest OK-VQA score (52.63), indicating that direct representation proximity remains highly competitive when downstream tasks reward vector proximity rather than relational structure. Across all settings, objective selection must be driven explicitly by the downstream task requirements.

\paragraph{Observations.}
Synthesizing results across these distinct sub-domains yields three overarching insights:
\begin{enumerate}
    \item \textbf{Relational superiority:} Relational and contrastive objectives consistently outperform purely pointwise feature matching when downstream success depends on preserving ranking, retrieval, or global cross-modal alignment topologies.
    \item \textbf{Dynamic composition behavior:} While hybrid, multi-signal objectives generally improve baseline performance, they are not universally sufficient; the relative importance and interaction of each individual component shift drastically under severe student model compression.
    \item \textbf{Fragility of architectural homogeneity:} Teacher-student architectural homogeneity remains the most fragile assumption in the literature. Layer-level alignments require strictly compatible internal hidden dimensions and break down under cross-architecture deployment. When cross-architecture compatibility is uncertain, contrastive and logit-based objectives provide significantly more portability, whereas feature-level supervision should be reserved for architecturally identical model pairs.
\end{enumerate}
\section{Datasets and Evaluations}
\label{sec:vlm-datasets}
This section summarises the datasets commonly used for training and evaluating VLM distillation methods.

\begin{table*}[p]
\centering
\small
\begin{tabular}{llrll}
\toprule
\textbf{Dataset} & \textbf{Year} &
\textbf{Image-Text Pairs} & \textbf{Language} & \textbf{Public} \\
\midrule
\multicolumn{5}{c}{\textit{General VLM Pre-training (Public)}} \\
\midrule
SBU Caption~\cite{ordonez2011im2text}              & 2011 & 1M          & English            & \checkmark \\
COCO Caption~\cite{lin2014microsoft}             & 2015 & 1.5M        & English            & \checkmark \\
YFCC100M~\cite{thomee2016yfcc100m}                 & 2015 & 100M        & English            & \checkmark \\
Visual Genome (VG)~\cite{krishna2017visual}       & 2017 & 5.4M$^{\S}$ & English            & \checkmark \\
Conceptual Captions (CC3M)~\cite{sharma2018conceptual}  & 2018 & 3.3M     & English            & \checkmark \\
Localized Narratives (LN)~\cite{ponttuset2020connecting}   & 2020 & 0.87M    & English            & \checkmark \\
Conceptual 12M (CC12M)~\cite{changpinyo2021conceptual12m}   & 2021 & 12M         & English            & \checkmark \\
Wikipedia-based Image Text (WIT)~\cite{srinivasan2021wit} & 2021 & 37.6M & 108 Languages   & \checkmark \\
Red Caps (RC)~\cite{desai2021redcaps}            & 2021 & 12M         & English            & \checkmark \\
LAION400M~\cite{schuhmann2021laion400m}                & 2021 & 400M        & English            & \checkmark \\
LAION5B~\cite{schuhmann2022laion5b}                  & 2022 & 5B          & > 100 Languages & \checkmark \\
WuKong~\cite{gu2022wukong}                   & 2022 & 100M        & Chinese            & \checkmark \\
\midrule
\multicolumn{5}{c}{\textit{General VLM Pre-training (Non-public)}} \\
\midrule
CLIP~\cite{radford2021learning}                     & 2021 & 400M        & English            & $\times$   \\
ALIGN~\cite{jia2021scaling}                    & 2021 & 1.8B        & English            & $\times$   \\
FILIP~\cite{yao2021filip}                    & 2021 & 300M        & English            & $\times$   \\
WebLI~\cite{chen2023pali}                    & 2022 & 10B         & 109 Languages      & $\times$   \\
\midrule
\multicolumn{5}{c}{\textit{Auxiliary / Supplementary Pre-training}} \\
\midrule
JFT3B$^{\ddagger}$~\cite{sun2017revisiting}       & ---  & $\sim$3B images & English        & $\times$   \\
C4$^{\ddagger}$~\cite{raffel2020exploring}          & 2020 & $\sim$750\,GB text & English      & \checkmark \\
Object365$^{\ddagger}$~\cite{shao2019objects365}   & 2019 & 638K images & English            & \checkmark \\
Gold-G$^{\ddagger}$~\cite{kamath2021mdetr}      & 2021 & 0.8M        & English            & \checkmark \\
\midrule
\multicolumn{5}{c}{\textit{VLM Knowledge Distillation \& Instruction Tuning}} \\
\midrule
RLAIF-V-Dataset$^{\dagger}$~\cite{yu2024rlaifv}   & 2024 & 83K    & English            & \checkmark \\
Mantis-Instruct$^{\dagger}$~\cite{jiang2024mantis}   & 2024 & 721K   & English            & \checkmark \\
LLaVA-558K$^{\dagger}$~\cite{liu2023visual}        & 2023 & 558K   & English            & \checkmark \\
LLaVA-mix-665K$^{\dagger}$~\cite{liu2024improved}    & 2023 & 665K   & English            & \checkmark \\
LLaVA-OneVision$^{\dagger}$~\cite{li2024llavaonevision}   & 2024 & $\sim$4M & English          & \checkmark \\
JourneyDB~\cite{sun2023journeydb}                & 2023 & 4M+         & English            & \checkmark \\
SEED-Data-Edit (Part-2\&3)~\cite{ge2024seeddataedit} & 2024 & 147K  & English            & \checkmark \\
UltraFeedback$^{\dagger}$~\cite{cui2024ultrafeedback} & 2023 & 64K        & English            & \checkmark \\
RLHF-V$^{\dagger}$~\cite{yu2024rlhfv} & 2024 & 1.4K/5.7K (HF)        & English            & \checkmark \\
\midrule
\multicolumn{5}{c}{\textit{Remote Sensing Domain}} \\
\midrule
LHRS-Align~\cite{muhtar2024lhrsbot}               & 2024 & 1.15M       & English            & \checkmark \\
GeoChat-Instruct$^{\dagger}$~\cite{kuckreja2024geochat}  & 2024 & 306K   & English            & \checkmark \\
LHRS-Instruct$^{\dagger}$~\cite{muhtar2024lhrsbot}     & 2024 & 39.8K  & English            & \checkmark \\
SkySenseGPT$^{\dagger}$~\cite{luo2024skysensegpt}       & 2024 & 381K   & English            & \checkmark \\
SkyScript~\cite{wang2024skyscript}                & 2024 & 2.6M / 5.2M        & English            & \checkmark \\
RemoteCLIP~\cite{liu2024remoteclip}               & 2024 & ---         & English            & \checkmark \\
VHM~\cite{pang2024vhm}                      & 2024 & ---         & English            & \checkmark \\
\bottomrule
\end{tabular}%
\caption{Summary of datasets used for VLM training and distillation.
         $\dagger$ Num.\ of samples refers to instruction/preference pairs
         rather than raw image-text pairs.
         $\ddagger$ Auxiliary dataset; may not consist solely of
         image-text pairs.
         $\S$ Num.\ of samples refers to region descriptions rather
         than images.}
\label{tab:training_datasets}
\end{table*}

\subsection{Datasets}
\subsubsection{Datasets for Training}
As summarized in Table~\ref{tab:training_datasets}, the data landscape for vision--language model (VLM) training has evolved from relatively small, curated English-caption datasets toward web-scale and increasingly multilingual corpora. Early public resources such as SBU Caption \cite{ordonez2011im2text}, COCO Caption \cite{lin2014microsoft}, Visual Genome \cite{krishna2017visual}, and Conceptual Captions \cite{sharma2018conceptual} established the basic image--text supervision paradigm, whereas later datasets such as WIT, LAION400M, and LAION5B substantially expanded both scale and linguistic coverage. At the same time, several influential pretrained VLMs were built on large non-public corpora, such as CLIP, ALIGN, FILIP, and WebLI, indicating that proprietary data remains a major factor in scaling high-capacity models. Another clear trend is the growing separation between \emph{pre-training} data and \emph{post-training} data: while representation learning typically relies on massive web-scale corpora, knowledge distillation and instruction tuning increasingly depend on smaller but more curated datasets, including LLaVA-style instruction data, preference-learning resources, and edit-oriented or feedback-based supervision. Domain-specific adaptation follows a similar pattern. In remote sensing, for example, recent works combine large-scale alignment corpora with comparatively smaller instruction-tuning datasets, reflecting a broader shift from generic cross-modal alignment toward task-aware and domain-specialized supervision (Table~\ref{tab:training_datasets}).

\begin{table*}[t]
\centering
\small
\setlength{\tabcolsep}{4pt}
\renewcommand{\arraystretch}{1.05}

\begin{tabular*}{\textwidth}{@{\extracolsep{\fill}}%
p{5.0cm}
c
c
r
r
p{2.8cm}}

\toprule
Dataset & Year & Classes & Training & Testing & Eval. Metric \\
\midrule

\multicolumn{6}{c}{\textit{Image Classification}} \\
\midrule

MNIST~\cite{lecun1998gradient} & 1998 & 10 & 60,000 & 10,000 & Accuracy \\

Caltech-101~\cite{feifei2004learning} & 2004 & 102 & 3,060 & 6,085 & Mean Per Class \\

PASCAL VOC 2007 Classif.~\cite{everingham2010pascal} 
& 2007 & 20 & 5,011 & 4,952 & 11-point mAP \\

Oxford 102 Flowers~\cite{nilsback2008automated} 
& 2008 & 102 & 2,040 & 6,149 & Mean Per Class \\

CIFAR-10~\cite{krizhevsky2009learning} 
& 2009 & 10 & 50,000 & 10,000 & Accuracy \\

CIFAR-100~\cite{krizhevsky2009learning} 
& 2009 & 100 & 50,000 & 10,000 & Accuracy \\

ImageNet-1K~\cite{deng2009imagenet} 
& 2009 & 1,000 & 1,281,167 & 50,000 & Accuracy \\

SUN397~\cite{xiao2010sun} 
& 2010 & 397 & 19,850 & 19,850 & Accuracy \\

SVHN~\cite{netzer2011reading} 
& 2011 & 10 & 73,257 & 26,032 & Accuracy \\

STL-10~\cite{coates2011analysis} 
& 2011 & 10 & 1,000 & 8,000 & Accuracy \\

GTSRB~\cite{stallkamp2011gtsrb} 
& 2011 & 43 & 26,640 & 12,630 & Accuracy \\

KITTI Distance~\cite{geiger2012we,zhai2019large} 
& 2012 & 4 & 6,770 & 711 & Accuracy \\

IIIT5K~\cite{mishra2012scene} 
& 2012 & 36 & 2,000 & 3,000 & Accuracy \\

Oxford-IIIT Pets~\cite{parkhi2012cats} 
& 2012 & 37 & 3,680 & 3,669 & Mean Per Class \\

Stanford Cars~\cite{krause2013collecting} 
& 2013 & 196 & 8,144 & 8,041 & Accuracy \\

FGVC Aircraft~\cite{maji2013fine} 
& 2013 & 100 & 6,667 & 3,333 & Mean Per Class \\

FER2013~\cite{goodfellow2013challenges} 
& 2013 & 8 & 32,140 & 3,574 & Accuracy \\

Rendered SST2~\cite{zhai2019large} 
& 2013 & 2 & 7,792 & 1,821 & Accuracy \\

Describable Textures (DTD)~\cite{cimpoi2014describing} 
& 2014 & 47 & 3,760 & 1,880 & Accuracy \\

Food-101~\cite{bossard2014food} 
& 2014 & 102 & 75,750 & 25,250 & Accuracy \\

Birdsnap~\cite{berg2014birdsnap} 
& 2014 & 500 & 42,283 & 2,149 & Accuracy \\

RESISC45~\cite{cheng2017remote} 
& 2017 & 45 & 3,150 & 25,200 & Accuracy \\

CLEVR Counts~\cite{johnson2017clevr} 
& 2017 & 8 & 2,000 & 500 & Accuracy \\

PatchCamelyon~\cite{veeling2018rotation} 
& 2018 & 2 & 294,912 & 32,768 & Accuracy \\

EuroSAT~\cite{helber2019eurosat} 
& 2019 & 10 & 10,000 & 5,000 & Accuracy \\

Hateful Memes~\cite{kiela2020hateful} 
& 2020 & 2 & 8,500 & 500 & ROC AUC \\

Country211~\cite{radford2021learning} 
& 2021 & 211 & 43,200 & 21,100 & Accuracy \\

\bottomrule
\end{tabular*}
\caption{Summary of datasets used for VLM evaluation (Part I: image classification).
``---'' denotes not applicable or not reported.}
\label{tab:eval_datasets_1}
\end{table*}

\begin{table*}[t]
\centering
\small
\setlength{\tabcolsep}{4pt}
\renewcommand{\arraystretch}{1.05}

\begin{tabular*}{\textwidth}{@{\extracolsep{\fill}}%
p{4.2cm}
c
c
r
r
p{3.0cm}}

\toprule
Dataset & Year & Classes & Training & Testing & Eval.Metric \\
\midrule

\multicolumn{6}{c}{\textit{Image-Text Retrieval}} \\
\midrule

Flickr30K~\cite{young2014flickr30k} & 2014 & --- & 31,783 & --- & Recall \\
COCO Caption~\cite{lin2014microsoft} & 2015 & --- & 82,783 & 5,000 & Recall \\

\midrule

\multicolumn{6}{c}{\textit{Action Recognition}} \\
\midrule

UCF101~\cite{soomro2012ucf101} & 2012 & 101 & 9,537 & 1,794 & Accuracy \\
Kinetics700~\cite{carreira2019short} & 2019 & 700 & 494,801 & 31,669 & Mean (Top-1, Top-5) \\
RareAct~\cite{miech2020rareact} & 2020 & 122 & 7,607 & --- & mWAP, mSAP \\

\midrule

\multicolumn{6}{c}{\textit{Object Detection}} \\
\midrule

COCO 2014 Detection~\cite{lin2014microsoft} & 2014 & 80 & 83,000 & 41,000 & box mAP \\
COCO 2017 Detection~\cite{lin2014microsoft} & 2017 & 80 & 118,000 & 5,000 & box mAP \\
LVIS~\cite{gupta2019lvis} & 2019 & 1,203 & 118,000 & 5,000 & box mAP \\
ODinW~\cite{li2022glip} & 2022 & 314 & 132,413 & 20,070 & box mAP \\

\midrule

\multicolumn{6}{c}{\textit{Semantic Segmentation}} \\
\midrule

PASCAL VOC 2012 Seg.~\cite{everingham2010pascal} & 2012 & 20 & 1,464 & 1,449 & mIoU \\
PASCAL Context~\cite{mottaghi2014role} & 2014 & 459 & 4,998 & 5,105 & mIoU \\
Cityscapes~\cite{cordts2016cityscapes} & 2016 & 19 & 2,975 & 500 & mIoU \\
ADE20K~\cite{zhou2017scene} & 2017 & 150 & 25,574 & 2,000 & mIoU \\

\bottomrule
\end{tabular*}
\caption{Summary of datasets used for VLM evaluation (Part II: retrieval, action recognition, detection, and segmentation). ``---'' denotes not applicable or not reported.}
\label{tab:eval_datasets_2}
\end{table*}

\begin{table*}[t]
\centering
\small
\setlength{\tabcolsep}{4pt}
\renewcommand{\arraystretch}{1.05}

\begin{tabular*}{\textwidth}{@{\extracolsep{\fill}}%
p{4.1cm}
c
c
r
r
p{2.6cm}}

\toprule
Dataset & Year & Classes & Training & Testing & Eval.Metric \\
\midrule

\multicolumn{6}{c}{\textit{Multimodal Visual Question Answering}} \\
\midrule

VQAv2~\cite{goyal2017making} & 2017 & --- & 443,757 & 81,434 & VQA Score \\
OK-VQA~\cite{marino2019okvqa} & 2019 & --- & 9,009 & 5,046 & Accuracy \\
TextVQA~\cite{singh2019towards} & 2019 & --- & 34,602 & 5,734 & Accuracy \\
GQA~\cite{hudson2019gqa} & 2019 & --- & 943,000 & 12,578 & Accuracy \\
VizWiz~\cite{gurari2018vizwiz} & 2020 & --- & 20,523 & 8,000 & Accuracy \\
ScienceQA (image)~\cite{lu2022learn} & 2022 & --- & 12,726 & 4,241 & Accuracy \\

\midrule

\multicolumn{6}{c}{\textit{Multimodal Capability Benchmarks}} \\
\midrule

MME~\cite{fu2023mme} & 2023 & 14 & --- & 2,194 & MME Score \\
MMBench~\cite{liu2024mmbenchmultimodalmodelallaround} & 2023 & --- & --- & 4,329 & Accuracy \\
MMBench-CN~\cite{liu2024mmbenchmultimodalmodelallaround} & 2023 & --- & --- & 4,329 & Accuracy \\
POPE~\cite{li2023pope} & 2023 & --- & --- & 9,000 & Accuracy / F1 \\
MMMU~\cite{yue2024mmmumassivemultidisciplinemultimodal} & 2024 & 30 & --- & 11,500 & Accuracy \\
MMStar~\cite{chen2024mmstar} & 2024 & 6 & --- & 1,500 & Accuracy \\
HallusionBench~\cite{guan2024hallusionbench} & 2024 & --- & --- & 1,129 & Accuracy \\
MathVista (mini)~\cite{lu2024mathvista} & 2024 & --- & --- & 1,000 & Accuracy \\
OCRBench~\cite{liu2023ocrbench} & 2024 & --- & --- & 1,000 & OCRBench score  \\
AI2D~\cite{kembhavi2016diagram} & 2022 & --- & 12,413 & 3,088 & Accuracy \\
MMVet~\cite{yu2023mmvet} & 2023 & 6 & --- & 218 & GPT-4 based scoring\\

\bottomrule
\end{tabular*}
\caption{Summary of datasets used for VLM evaluation (Part III: VQA and general multimodal capability benchmarks). ``---'' denotes not applicable or not reported.}
\label{tab:eval_datasets_3}
\end{table*}





\begin{table*}[ht]
\centering
\small
\setlength{\tabcolsep}{4pt}
\renewcommand{\arraystretch}{1.05}

\begin{tabular*}{\textwidth}{@{\extracolsep{\fill}}%
p{4.2cm}
c
c
r
r
p{2.8cm}}

\toprule
Dataset & Year & Classes & Training & Testing & Eval.Metric \\
\midrule

\multicolumn{6}{c}{\textit{Hallucination Assessment}} \\
\midrule

Object HalBench~\cite{rohrbach2018object} & 2023 & --- & --- & 300 & Accuracy \\
MMHal-Bench~\cite{sun2023mmhal} & 2023 & --- & --- & 96 & Hallucination Rate \\
LLaVA-Bench (In-the-Wild)~\cite{liu2023visual} & 2023 & --- & --- & 60 & GPT 4 based scoring \\

\midrule

\multicolumn{6}{c}{\textit{Image Captioning}} \\
\midrule

COCO Test 2017~\cite{lin2014microsoft} & 2017 & --- & 118,000 & 5,000 & CIDEr / BLEU \\

\midrule

\multicolumn{6}{c}{\textit{Image Generation}} \\
\midrule

GenEval~\cite{ghosh2023geneval} & 2023 & 6 & --- & 533 & Overall Score \\

\midrule

\multicolumn{6}{c}{\textit{Image Editing}} \\
\midrule

GEdit-Bench EN~\cite{liu2025step1xedit} & 2025 & --- & --- & --- & G\_SC, G\_PQ, G\_O \\
GEdit-Bench CN~\cite{liu2025step1xedit} & 2025 & --- & --- & --- & G\_SC, G\_PQ, G\_O \\

\bottomrule
\end{tabular*}
\caption{Summary of datasets used for VLM evaluation 
(Part IV: hallucination, captioning, generation, and editing). 
``---'' denotes not applicable or not reported. 
For GEdit-Bench, G\_SC, G\_PQ, and G\_O denote the GPT-based 
Semantic Consistency, Perceptual Quality, and Overall scores, respectively. 
For GenEval, Overall Score denotes the mean correctness score across six compositional generation tasks.}
\label{tab:eval_datasets_4}
\end{table*}

\begin{table*}[t]
\centering
\small
\setlength{\tabcolsep}{4pt}
\renewcommand{\arraystretch}{1.05}

\begin{tabular*}{\textwidth}{@{\extracolsep{\fill}}%
p{4.2cm}
c
c
r
r
p{2.9cm}}

\toprule
Dataset & Year & Classes & Training & Testing & Eval.Metric \\
\midrule

\multicolumn{6}{c}{\textit{RS Image Classification}} \\
\midrule

NWPU-RESISC45~\cite{cheng2017remote} & 2017 & 45 & --- & 31,500 & Top-1 Acc \\
AID~\cite{xia2017aid} & 2017 & 30 & --- & 10,000 & Top-1 Acc \\
SIRI-WHU~\cite{zhao2016fisher} & 2016 & 12 & --- & 2,400 & Top-1 Acc \\
WHU-RS19~\cite{xia2010structural,dai2011satellite} & --- & 19 & --- & 950 & Top-1 Acc \\
fMoW~\cite{christie2018functional} & 2018 & 63 & --- & 16,948 & Top-1 Acc \\
EuroSAT (RS)~\cite{helber2019eurosat} & 2019 & 10 & --- & 27,000 & Top-1 Acc \\
METERML~\cite{zhu2022meterml} & --- & --- & --- & --- & Top-1 Acc \\

\midrule

\multicolumn{6}{c}{\textit{RS Image-Text Retrieval}} \\
\midrule

UCM-Caption~\cite{qu2016deepsemantic} & 2011 & --- & --- & 2,100 & R@1, R@5 \\
RSICD~\cite{lu2017exploring} & 2017 & --- & 8,734 & 10,921 & R@1, R@5 \\
SkyScript~\cite{wang2024skyscript} & 2024 & --- & --- & --- & Top-1 / R@1 \\

\midrule

\multicolumn{6}{c}{\textit{RS Visual Question Answering}} \\
\midrule

RSVQA-HR~\cite{lobry2020rsvqa} & 2020 & --- & --- & --- & Accuracy \\
RSVQA-LR~\cite{lobry2020rsvqa} & 2020 & --- & --- & --- & Accuracy \\

\midrule

\multicolumn{6}{c}{\textit{RS Visual Grounding}} \\
\midrule

VG-DIOR~\cite{zhan2023rsvg} & 2023 & --- & --- & --- & Acc@IoU$>0.5$ \\

\midrule

\multicolumn{6}{c}{\textit{RS General Knowledge}} \\
\midrule

LHRS-Bench~\cite{muhtar2024lhrsbot} & 2024 & 11 & --- & --- & Accuracy \\

\bottomrule
\end{tabular*}
\caption{Summary of datasets used for VLM evaluation (Part V: remote sensing benchmarks). ``---'' denotes not applicable or not reported.}
\label{tab:eval_datasets_5}
\end{table*}

\subsubsection{Datasets for Evaluation}
Table~\ref{tab:eval_datasets_1}--\ref{tab:eval_datasets_5} show that VLM evaluation has become increasingly broad and multi-dimensional, extending well beyond conventional image classification or retrieval. Classical vision benchmarks such as ImageNet, CIFAR, COCO, and VOC remain important anchors for measuring core perceptual performance, but recent evaluation practice places much greater emphasis on multimodal reasoning, visual question answering, hallucination robustness, OCR capability, and instruction-following behavior. This trend is reflected in the growing use of specialized benchmarks such as MME, MMBench, MMMU, MMStar, HallusionBench, MathVista, OCRBench, and MMVet, which probe more fine-grained capabilities than traditional recognition datasets alone. At the same time, evaluation is becoming increasingly domain-aware: remote-sensing VLMs are now assessed not only on classification and retrieval, but also on visual question answering, grounding, and broader knowledge-oriented benchmarks. Overall, the benchmark distribution in Table~\ref{tab:eval_datasets_1}--\ref{tab:eval_datasets_5} suggests that modern VLM evaluation is no longer centered on a single task family; instead, it requires a diverse suite of datasets that jointly capture perception, reasoning, robustness, and domain generalization.
\subsection{Evaluation Metrics in Vision-Language Model Distillation}
\label{subsec:vlm-kd-metrics}

Evaluation in vision-language model (VLM) distillation is typically performed using standard downstream task metrics rather than distillation-specific criteria. In practice, the most commonly reported metrics are accuracy-based measures for classification and question answering, ranking-based measures for retrieval, and overlap-based measures for generation. For classification-style tasks, the most common metric is \emph{Accuracy}, defined as
\[
\mathrm{Accuracy} = \frac{1}{N}\sum_{i=1}^{N}\mathbf{1}\{\hat{y}_i = y_i\},
\]
where \(\hat{y}_i\) and \(y_i\) denote the predicted and ground-truth labels for the \(i\)-th example. In some settings, especially when class imbalance is relevant, \emph{F1-score} is also reported:
\[
\mathrm{F1} = 2 \cdot \frac{\mathrm{Precision}\cdot\mathrm{Recall}}{\mathrm{Precision}+\mathrm{Recall}}.
\]
These metrics are widely used when evaluating whether the distilled student preserves the teacher's decision quality on classification, VQA, or multiple-choice multimodal reasoning tasks. For retrieval-oriented VLMs, especially CLIP-style dual-encoder models, the dominant metrics are \emph{Recall@K} and sometimes \emph{Mean Reciprocal Rank (MRR)}. Recall@K measures whether the correct target appears in the top-\(K\) retrieved results:
\[
\mathrm{Recall}@K = \frac{1}{N}\sum_{i=1}^{N}\mathbf{1}\{\mathrm{rank}_i \le K\},
\]
where \(\mathrm{rank}_i\) is the rank of the correct match for query \(i\). MRR is defined as
\[
\mathrm{MRR} = \frac{1}{N}\sum_{i=1}^{N}\frac{1}{\mathrm{rank}_i}.
\]
Among these, \(\mathrm{R}@1\), \(\mathrm{R}@5\), and \(\mathrm{R}@10\) are the most frequently reported, with \(\mathrm{R}@1\) usually serving as the headline retrieval metric. For generative VLMs, such as captioning or instruction-following models, the most common automatic metrics are \emph{BLEU}, \emph{ROUGE-L}, and \emph{CIDEr}. BLEU evaluates \(n\)-gram precision with a brevity penalty:
\[
\mathrm{BLEU} = \mathrm{BP}\cdot \exp\left(\sum_{n=1}^{N} w_n \log p_n\right),
\]
where \(p_n\) is the modified \(n\)-gram precision, \(w_n\) is the corresponding weight, and \(\mathrm{BP}\) denotes the brevity penalty. ROUGE-L is based on the longest common subsequence (LCS) between a candidate sequence \(Y\) and a reference sequence \(X\):
\[
R_{\mathrm{LCS}} = \frac{\mathrm{LCS}(X,Y)}{|X|}, \qquad
P_{\mathrm{LCS}} = \frac{\mathrm{LCS}(X,Y)}{|Y|},
\]
with the corresponding F-score
\[
\mathrm{ROUGE\mbox{-}L} =
\frac{(1+\beta^2)R_{\mathrm{LCS}}P_{\mathrm{LCS}}}
{R_{\mathrm{LCS}}+\beta^2 P_{\mathrm{LCS}}}.
\]
CIDEr measures consensus between the generated caption and reference captions using TF-IDF weighted \(n\)-gram similarity:
\[
\mathrm{CIDEr} \approx \frac{1}{M}\sum_{m=1}^{M}\sum_{n=1}^{N}
\frac{\mathbf{g}^{\text{cand}}_n \cdot \mathbf{g}^{\text{ref}(m)}_n}
{\|\mathbf{g}^{\text{cand}}_n\|\;\|\mathbf{g}^{\text{ref}(m)}_n\|},
\]
where \(\mathbf{g}_n\) denotes the TF-IDF representation of \(n\)-grams. In practice, CIDEr is often treated as one of the most informative single metrics for captioning-style evaluation.

Some works additionally report calibration quality using \emph{Expected Calibration Error (ECE)}, which measures the discrepancy between model confidence and empirical correctness:
\[
\mathrm{ECE} = \sum_{m=1}^{M}\frac{|B_m|}{N}\,
\left|\mathrm{acc}(B_m)-\mathrm{conf}(B_m)\right|,
\]
where \(B_m\) is the \(m\)-th confidence bin. Although less universal than task accuracy or retrieval metrics, ECE is useful when the goal is to assess whether distillation improves the reliability of the student's confidence estimates. Overall, the most commonly used metrics in VLM distillation are therefore \emph{Accuracy/F1} for classification-style tasks, \emph{Recall@K} (especially \(\mathrm{R}@1\), \(\mathrm{R}@5\), and \(\mathrm{R}@10\)) and \emph{MRR} for retrieval, and \emph{BLEU}, \emph{ROUGE-L}, and \emph{CIDEr} for generation. Their choice is mainly determined by the downstream task on which the distilled student is evaluated.

\subsection{Critical Gaps in Current Benchmarking Practices}
\label{subsec:benchmark-gaps}
While the downstream benchmarks listed in Table~\ref{tab:eval_datasets_1}--\ref{tab:eval_datasets_5} provide valuable indicators of aggregate student capability, a critical analysis of current evaluation protocols reveals a fundamental limitation: \emph{they measure absolute task accuracy rather than successful distillation}. That is, current metrics confirm whether a student model can solve a given task, but fail to verify whether the student has faithfully inherited the teacher's specific behavioral, representational, and architectural properties, or independently achieved similar performance via alternate shortcuts. We identify four critical gaps in current VLM distillation evaluation practice.

\paragraph{Grounding Fidelity.}
Standard VQA benchmarks such as VQAv2 measure answer accuracy but not whether the student attends to the same visual regions as the teacher. A student can produce correct answers by exploiting language priors without visual grounding. To our knowledge, no existing VLM distillation paper directly measures grounding fidelity, for instance by comparing teacher-student attention map alignment on held-out inputs or by evaluating on grounding-specific benchmarks such as RefCOCO, Visual Genome Relation, or the ARO benchmark (Attribute, Relation, and Order). This gap is particularly consequential given that cross-modal feature distillation methods such as Align-KD and EM-KD are explicitly motivated by the goal of transferring visual grounding—yet their success is evaluated only through aggregate VQA accuracy.

\paragraph{Hallucination.}
POPE measures object hallucination via binary existence questions, and HallusionBench targets the entanglement between language priors and visual evidence, but these benchmarks are rarely used jointly in distillation evaluations. More importantly, no paper examines whether the student's hallucination profile matches the teacher's. This distinction matters: a distilled model that hallucinates less than the teacher has not faithfully reproduced it; one that hallucinates more has introduced a new failure mode not present in the teacher. Reporting hallucination metrics relative to the teacher baseline, using complementary tools such as Object HalBench and MMHal-Bench alongside POPE, would provide a more complete characterization of what distillation preserves or degrades.

\paragraph{Robustness Under Distribution Shifts.}
For contrastive VLMs, works such as MobileCLIP report IN-shift - the average zero-shot accuracy across five ImageNet benchmarks: ImageNet-V2, ImageNet-A, ImageNet-O, ImageNet-R, and ObjectNet —alongside standard IN-val accuracy, enabling assessment of representational robustness. However, generative VLM distillation papers report neither of these robustness metrics. A student that matches teacher accuracy on in-distribution benchmarks such as MMB or VQAv2 but degrades faster under distribution shift has not successfully inherited the teacher's representational robustness. Adopting equivalent out-of-distribution evaluation protocols for generative VLMs would be a meaningful step toward measuring this.

\paragraph{Efficiency-Quality Trade-off Metrics.}
Latency and parameter count are reported inconsistently across papers. MobileCLIP and MobileCLIP2 report latency on specific hardware (iPhone 12 Pro Max) alongside parameter counts, enabling meaningful efficiency comparisons. By contrast, generative VLM distillation papers typically report only parameter counts and LLM backbone size, omitting FLOPs and inference latency entirely. A standardized reporting protocol - parameters, FLOPs, and latency on a reference device - would substantially improve comparability across methods and make efficiency-quality trade-off curves tractable to construct.

\subsection{Training Data and Evaluation Paradigm Evaluation.}
\paragraph{Evolution of Training Data.} As demonstrated in Table \ref{tab:eval_datasets_1}, VLM training data exhibits a growing structural separation between generic pre-training and task-aware post-training that reflects a fundamental shift in what knowledge distillation is actually transferring. The earliest datasets: SBU Caption, COCO Caption, Conceptual Captions established the basic image-text supervision paradigm, where scale was the primary lever, driving successive scaling from CC3M to LAION-400M to LAION-5B under the assumption that more diverse web-crawled pairs would produce richer student representations. However, web-crawled corpora carry systematic noise and a bias toward short factual descriptions that do not reflect the complex reasoning chains a capable teacher exhibits: raw scale could not substitute for curation quality. This motivates a decisive shift: modern distillation depends on task-specific, curated datasets. LLaVA-mix-665K provides structured instruction-following pairs; UltraFeedback and RLHF-V supply preference feedback that transfers the teacher's quality judgements rather than its token distributions. As the distillation objective evolved, the instruction dataset became the primary determinant of what behavioral capabilities get transferred. A parallel trend is the emergence of domain-specific distillation corpora. Remote sensing is the clearest example: general corpora are supplemented with SkySenseGPT and GeoChat-Instruct, reflecting that VLMs trained on internet imagery encode a systematic bias against satellite perspectives. Distilling from such teachers without domain-adapted supervision transmits that bias alongside the knowledge - a fundamental limitation of black-box sequence distillation that dataset specialization directly addresses.

\paragraph{Evolution of Evaluation Paradigm.} 
The evolution of evaluation benchmarks reveals what the field progressively discovered it was failing to measure. Early distillation was evaluated on ImageNet, CIFAR, and COCO - benchmarks inherited from computer vision and vision-language learning that primarily measured classification, retrieval, captioning, or detection performance. This framing was coherent for contrastive VLMs, where IN-val accuracy and Flickr R@1 meaningfully summarized capability preservation. However, it broke down for generative VLMs. A student matching its teacher's IN-val accuracy might still hallucinate objects, or produce fluent but factually incorrect responses. The shift was a transition toward holistic benchmarks that each target a distinct failure mode: MME disaggregates perception and cognition; MMMU introduces expert-level multi-disciplinary reasoning that resists pattern matching; HallusionBench targets the entanglement between language priors and visual evidence that standard VQA metrics cannot expose. Each benchmark's emergence can be read as a post-hoc diagnosis: the community observed a failure mode in distilled models, constructed an instrument to measure it, then used that instrument to identify the behavioral fidelity. This redefinition of success has a direct implication for distillation methodology: a method that recovers VQAv2 accuracy while degrading POPE or MMMU scores has not successfully distilled the teacher: it has selectively compressed some capabilities while discarding others. The shift to multi-dimensional evaluation is therefore not a measurement convention but a claim about what distillation in the VLM setting is required to preserve.
\section{Knowledge Distillation for Vision-Language-Action Models}
\label{app:vla}

Knowledge distillation in Vision-Language-Action (VLA) models has become a general mechanism for improving data quality, representation richness, reasoning-action transfer, and deployment efficiency. Viewed from this perspective, recent VLA distillation methods can be organized by where knowledge is injected into the pipeline: the training distribution, the perceptual and action representation, the policy backbone, or the inference process itself.

At the data level, distillation is increasingly used to replace or refine expensive human demonstrations. RLDG~\cite{xu2024rldg} shows that trajectories generated by converged RL specialists can serve as stronger supervision than teleoperated data while preserving the generalization benefits of the VLA backbone. PLD~\cite{xiao2025self} further addresses the mismatch between offline training data and rollout-time failure states by training residual recovery policies and distilling their corrective behaviors back into the generalist. In a more explicitly data-centric formulation, FT-NCFM~\cite{chen2025ft} compresses large training corpora into compact, high-value coresets through fact tracing and adversarial synthesis, reducing training cost without substantial performance loss. Together, these works suggest that in VLA, distillation often acts first as a tool for curating better supervision.

A second line of work leverages distillation to enrich representations beyond what standard RGB-conditioned VLAs can capture. LatBot~\cite{li2025latbot} learns transferable latent actions from large-scale manipulation videos and distills them into downstream VLAs, thereby injecting motion- and physics-aware priors before task-specific adaptation. GLaD~\cite{guo2025glad} and FD-VLA~\cite{zhao2026fdvla} extend the same principle to geometry and force, respectively, distilling privileged 3D or tactile information into latent tokens so that the deployed policy remains sensor-light at test time. VISTA~\cite{chen2026vista} addresses a related issue from the alignment side, first improving visual grounding in a surrogate task and then distilling that improved alignment into the instruction-following policy. In all cases, distillation serves as a bridge from auxiliary signals to a compact control policy that can operate under realistic sensing constraints.

Distillation is also increasingly used to manage the tension between high-level reasoning and low-level action execution. VITA-VLA~\cite{dong2025vita} transfers action competence from a smaller action-specialized model into a large VLM through hidden-state alignment and selective fine-tuning. DualVLA~\cite{fang2025dualvla} makes this trade-off explicit, arguing that na\"ive joint tuning can harm manipulation ability, and therefore uses dual-teacher supervision to preserve both reasoning and actuation performance. In the reverse direction, RPD~\cite{julg2025refined} distills a generalist VLA policy into a compact RL student, which can then continue improving through online interaction. These methods collectively frame distillation as a way to allocate competence across heterogeneous policies, rather than assuming a single model should learn reasoning and control equally well from scratch. Finally, a growing body of work treats distillation as a practical enabler of real-time deployment. Shallow-$\pi$~\cite{jeon2026shallow}, MoLe-VLA~\cite{zhang2025mole}, CEED-VLA~\cite{song2025ceed}, and AC$^2$-VLA~\cite{yu2026ac} all use distilled supervision to preserve policy quality while reducing latency, either through backbone compression, dynamic layer execution, consistency-based decoding, or structured sparsification. Beyond tabletop manipulation, the same principle extends to broader embodied settings: OmniReason~\cite{liu2025omnireason} distills spatiotemporal reasoning for interpretable autonomous driving, while RDT2~\cite{liu2026rdt2} uses multi-stage distillation to support real-time, cross-embodiment generalization. In conclusion, the recent literature suggests that knowledge distillation in VLA should be understood less as a narrow compression recipe and more as a unifying strategy for transferring privileged data, sensing, structure, and policy competence into deployable embodied agents.
\section{Knowledge Distillation for Vision--Language Embedding Models}
\label{app:embed}
Recent advances in vision--language (VL) embedding models increasingly leverage knowledge distillation from large multimodal models (LVLMs or MLLMs) to transfer richer semantic and ranking signals into efficient embedding architectures. Instead of relying solely on contrastive training, these approaches exploit stronger teachers such as cross-encoder rerankers or multimodal LLMs to provide fine-grained supervision. For instance, Qwen3-VL-Embedding and Qwen3-VL-Reranker employ a two-stage retrieval framework in which a powerful cross-encoder reranker produces soft relevance scores for query–candidate pairs; these scores are then distilled into the embedding model via distribution alignment over positive and hard-negative samples, enabling the bi-encoder to approximate reranking-level semantic discrimination while maintaining efficient retrieval \citep{li2026qwen3vlembeddingqwen3vlrerankerunifiedframework}. Similarly, UniME-V2 treats an MLLM as a semantic judge that assigns soft matching scores to query–candidate pairs drawn from a global candidate pool. The student embedding model is trained to align its similarity matrix with these soft judgments, effectively distilling high-level multimodal reasoning into a lightweight embedding representation \citep{gu2025unimev2mllmasajudgeuniversalmultimodal}.

Other work explores complementary distillation strategies to enhance the capability and generality of VL embeddings. xVLM2Vec introduces a self-knowledge distillation framework in which an LVLM-based embedding model serves as both teacher and student, enabling multilingual adaptation by aligning embeddings across translated image–text pairs while preserving the original English semantic structure \citep{musacchio2025xvlm2vecadaptinglvlmbasedembedding}. More broadly, recent studies explore using multimodal LLMs as teachers for universal embedding learning. By combining textual discriminative distillation with multimodal instruction tuning, these approaches transfer high-level semantic knowledge from large multimodal models into compact embedding representations that generalize across tasks such as retrieval, classification, and compositional reasoning \citep{gu2025breakingmodalitybarrieruniversal}. Together, these works highlight a growing paradigm in which large multimodal models supervise lightweight embedding systems, enabling them to inherit richer cross-modal semantics and stronger ranking capabilities.

In general, distillation for VL embedding models aims to align the embedding space produced by a student model $f_S(\cdot)$ with that of a stronger teacher model $f_T(\cdot)$. A common objective is feature-level alignment, which encourages the student embeddings to match teacher embeddings:

\begin{equation}
\mathcal{L}_{\mathrm{feat}} = \mathbb{E}_{x} \left\| f_S(x) - f_T(x) \right\|_2^2,
\end{equation}
where $x$ denotes an image--text input pair and $f_T$, $f_S$ represent the teacher and student embedding functions respectively.
When the teacher provides fine-grained ranking signals (e.g., from a reranker or MLLM judge), the student can also learn by matching the teacher's relevance distribution over a candidate set $\mathcal{D}$. Let $s_T(d_i|q)$ and $s_S(d_i|q)$ denote the teacher and student scores for document $d_i$ given query $q$. The teacher distribution is defined using a temperature $\tau$:
\begin{equation}
P_T(d_i|q) = \frac{\exp(s_T(d_i|q)/\tau)}{\sum_j \exp(s_T(d_j|q)/\tau)},
\end{equation}
and the student is trained to match this distribution via cross-entropy:
\begin{equation}
\mathcal{L}_{\mathrm{rank}} = - \sum_i P_T(d_i|q) \log P_S(d_i|q).
\end{equation}
These objectives allow lightweight embedding models to inherit semantic structure and ranking signals from stronger multimodal teachers, which has proven effective for improving retrieval-oriented VL representations.

\section{VLM Knowledge Distillation for Segmentation}
\label{app:seg}
Vision--language models (VLMs) trained on large-scale image--text corpora offer rich semantic knowledge that can be distilled into dense prediction models such as semantic segmentation networks. Models such as CLIP, trained on large-scale image--text corpora, encode rich open-vocabulary representations that can serve as powerful teachers for segmentation models. Instead of relying solely on pixel-level annotations, recent approaches leverage VLMs to provide supervision through feature distillation, pseudo-label generation, or language-guided alignment. These strategies allow segmentation systems to inherit the semantic knowledge learned from large-scale multimodal pretraining, enabling improved generalization and open-vocabulary recognition.

A common strategy is to extract dense supervision signals from VLM representations. For instance, MaskCLIP converts CLIP feature maps into pixel-wise pseudo-labels that can supervise segmentation networks without manual mask annotations \citep{zhou2022extractfreedenselabels}. Similarly, CLIP-based attention and similarity maps can provide localization cues for weakly supervised segmentation models \citep{lin2023clipefficientsegmentertextdriven}. Recent work further demonstrates that dense segmentation masks can be extracted directly from VLM representations using plug-and-play pipelines, allowing segmentation models to be trained without dense annotations \citep{DBLP:journals/corr/abs-2311-17095}. In addition, large foundation models can generate high-quality pseudo-labels that serve as effective supervision signals in weakly supervised segmentation settings \citep{jiang2023segmentgoodpseudolabelgenerator}. These approaches can be viewed as forms of knowledge distillation, where semantic information embedded in pretrained VLMs is transferred to task-specific segmentation networks.

Another line of research focuses on adapting frozen VLM representations for open-vocabulary semantic segmentation. Methods such as ZegCLIP \citep{zhou2023zegclipadaptingclipzeroshot}, Open-Vocabulary Semantic Segmentation with Frozen Vision-Language Models \citep{ma2022openvocabularysemanticsegmentationfrozen}, and Mask-Adapted CLIP \citep{liang2023open} demonstrate that pretrained CLIP encoders can provide strong semantic supervision when integrated with segmentation architectures. Simple baselines further show that aligning pixel embeddings with textual category embeddings allows segmentation models to recognize unseen classes during inference \citep{xu2022simplebaselineopenvocabularysemantic}. These ideas are extended to large-scale training setups that exploit image-level supervision to scale open-vocabulary segmentation models \citep{ghiasi2022scalingopenvocabularyimagesegmentation}. Unified frameworks such as FreeSeg also incorporate VLM supervision into more flexible segmentation pipelines supporting universal and open-vocabulary segmentation tasks \citep{qin2023freesegunifieduniversalopenvocabulary}.

Beyond feature transfer, language-guided and prompt-based approaches further exploit VLM knowledge for segmentation. Language-driven segmentation frameworks utilize textual descriptions to guide dense prediction models \citep{li2022languagedrivensemanticsegmentation}, while prompt-based methods combine text and image prompts to produce flexible segmentation outputs \citep{lüddecke2022imagesegmentationusingtext}. Prompt-learning strategies have also been proposed to enhance open-world segmentation by learning category-level prompts that better align visual and textual representations \citep{zhu2023segpromptboostingopenworldsegmentation}. In addition, recent work demonstrates that VLM supervision can support segmentation without human-provided labels \citep{chen2023exploringopenvocabularysemanticsegmentation} and even enable instance-level segmentation without manual mask annotations \citep{vs2023maskfreeovisopenvocabularyinstance}. More explicitly, distillation-based approaches such as CLIPSelf show that vision transformers can distill knowledge from VLM representations to improve open-vocabulary dense prediction \citep{wu2023clipself}. The distillation paradigm has also been extended beyond 2D images; for example, PartDistill transfers knowledge from vision--language models to perform 3D part segmentation \citep{umam2024partdistill3dshapesegmentation}. Overall, these studies highlight the potential of VLM knowledge distillation as a scalable and label-efficient strategy for building open-vocabulary segmentation systems.
\section{VLM Knowledge Distillation for Open-Vocabulary Object Detection}
\label{app:ovd}

Knowledge distillation from pretrained vision-language models (VLMs), especially CLIP \citep{radford2021learning}, has become one of the dominant paradigms for open-vocabulary object detection (OVD)~\cite{zhang2023vlmsurvey,wu2024towards,zhu2024survey,li2024owodsurvey}. Early work established the basic transfer recipe: ViLD~\cite{gu2021open} distilled image- and text-level semantics from a pretrained VLM into a two-stage detector, while HierKD~\cite{ma2022open} extended this idea to one-stage architectures through hierarchical global- and instance-level distillation. A central limitation of this paradigm, however, is the mismatch between image-level VLM supervision and region-level detection features. Much of the subsequent literature can be understood as attempts to narrow this gap. OV-OD~\cite{rasheed2022bridging} performs object-centric alignment and augments supervision with pseudo-labels; CLIPSelf~\cite{wu2023clipself} aligns dense region features with crop-level CLIP representations through self-distillation; OADP~\cite{wang2023object} and BARON~\cite{wu2023aligning} enrich the transfer unit from isolated proposals to object-aware or bag-of-regions representations; and DeCLIP~\cite{wang2025declip} improves local discriminability and spatial consistency by decoupling content and context features.

Recent work has focused less on whether VLM knowledge should be transferred and more on how to make that transfer detector-friendly. DK-DETR~\cite{li2023distilling} adapts distillation to DETR-style detectors with semantic and relational objectives, while HD-OVD~\cite{fu2025hierarchical} and CAKE~\cite{ma2025cake} emphasize multi-granularity or category-aware semantic transfer. Other methods refine the source of supervision itself: CCKT-Det~\cite{zhang2025cyclic} reduces reliance on extra supervision through cyclic contrastive transfer, and LBP~\cite{li2024learning} shows that background regions can also carry useful semantic cues instead of being treated purely as noise. MMC-Det~\cite{xu2024exploring} distills multi-modal contextual knowledge via a teacher fusion transformer trained with diverse masked language modeling, supervising concept-region similarity through attention scores. Related extensions have carried the same distillation perspective into adjacent settings, including simplified transfer schemes such as LP-OVOD~\cite{pham2024lp}, open-world detection~\cite{ma2025skdf}, and domain adaptation~\cite{ke2024vldadaptor}. These works suggest that the main challenge in distillation-based OVD is not the availability of VLM knowledge, but how to convert image-level, context-rich semantics into detector-compatible region representations that preserve local detail, inter-object relations, and background cues.
\section{Structured Comparison of Distillation Methods}
\label{sec:structured_comparison}

To provide a comprehensive overview of the VLM distillation landscape, this section systematically categorizes existing methods across the key dimensions of our proposed taxonomy. The following tables flatten specific branches of the taxonomy to facilitate direct comparison of methodological choices, including model architectures, distillation signals, teacher accessibility constraints, and evaluation paradigms. 

Specifically, Table~\ref{tab:logit_distillation} details response-based methods focusing on logit distillation. Table~\ref{tab:hidden-distillation} summarizes feature-based approaches that align intermediate hidden states. Table~\ref{tab:blackbox_distillation} outlines techniques operating under strict black-box teacher accessibility. Finally, Table~\ref{tab:crossmodal_distillation} presents methods designed to bridge cross-modal structural mismatches.

\begin{table*}[t]
\centering
\small
\setlength{\tabcolsep}{4pt}
\renewcommand{\arraystretch}{1.15}

\begin{tabularx}{\textwidth}{
@{}
p{1.8cm}
p{2.0cm}
p{2.0cm}
p{2.6cm}
p{1.2cm}
p{2.3cm}
X
@{}
}
\toprule

\textbf{Method} 
& \textbf{Teacher} 
& \textbf{Student} 
& \textbf{Signal} 
& \textbf{Access} 
& \textbf{Data} 
& \textbf{Eval} \\

\midrule

LLaVA-KD \cite{cai2025llava}
& Generative VLM
& Smaller generative VLM
& Logit + similarity distillation
& White-box
& 1.2M multimodal instruction samples
& VQA, MME, MMBench, POPE, MMMU \\

VLsI \cite{Lee_2025_CVPR}
& Large VLM
& Small VLM
& Verbalized layer-wise logit KL
& White-box
& Multimodal instruction data
& VLM understanding benchmarks \\

MASSV \cite{Ganesan2025MASSVMA}
& Target VLM
& Draft VLM
& Self-data + logit matching
& White-box
& Teacher-generated multimodal data
& Speculative decoding benchmarks \\

Align-KD \cite{Feng2024AlignKDDC}
& MobileVLM V2 7B
& MobileVLM V2 1.7B
& Logit + cross-modal alignment
& White-box
& ShareGPT4V, SQA, TextVQA
& GQA, SQA, TextVQA, MME, MMBench \\

GenRecal \cite{Lee2025GenRecalGA}
& Large VLM
& Small heterogeneous VLM
& Logit + feature recalibration
& White-box
& Large multimodal corpora
& AI2D, ChartQA, MathVista, MMMU \\

EM-KD \cite{Feng2025EMKDDE}
& Efficient large VLM
& Compact MLLM
& Vision semantic + affinity distillation
& White-box
& Vision-language understanding data
& Vision understanding and parsing benchmarks \\

PromptKD \cite{li2024promptkd}
& Large CLIP teacher
& Prompt-based CLIP
& KL-based logit distillation
& White-box
& Unlabeled domain images
& Zero-shot classification, DG \\

KDPL \cite{mistretta2024improving}
& CLIP/VLM teacher
& Prompt learner
& Prompt-level logit distillation
& White-box
& Unlabeled target-domain images
& Domain generalization, classification \\

CLIP-KD \cite{yang2024clip}
& Large CLIP teacher
& Small CLIP student
& Similarity/logit distillation
& White-box
& CC3M, LAION-style data
& Zero-shot classification, retrieval \\

AMMKD \cite{li2025ammkd}
& Multiple CLIP teachers
& Lightweight retrieval model
& Multi-teacher KL distillation
& White-box
& Image-text retrieval datasets
& Image-text retrieval \\

VL2Lite \cite{vl2lite}
& Large VLM
& Lightweight compact model
& Multimodal logit/feature distillation
& White-box
& Image classification datasets
& Image classification \\

VLM-KD \cite{Zhang2024VLMKDKD}
& Off-the-shelf VLM
& Long-tail classifier
& Free-form text/logit distillation
& White-box
& Long-tail recognition datasets
& Long-tail visual recognition \\

DHO \cite{Kang2025SimpleYE}
& VLM teacher
& Compact classifier
& Teacher prediction distillation
& White-box
& Semi-supervised image datasets
& ImageNet, fine-grained classification \\

MoPD \cite{chen2025mopd}
& Hard prompt teacher
& Soft prompt student
& Prompt mixture distillation
& White-box
& Domain classification datasets
& Prompt-based classification \\

Switch-KD \cite{sun2026switchkdvisualswitchknowledgedistillation}
& Generative VLM (3B)
& Generative VLM (0.5B)
& Visual-switch logit distillation
& White-box
& Multimodal instruction data
& Multimodal benchmarks \\

Prompt-stable KD \cite{MALLA2026108885}
& CLIP-based teacher
& Prompt-tuned student
& Prompt stability + logit consistency
& White-box
& Unlabeled target-domain images
& Zero-shot generalization \\

VLM-KD-IQA \cite{hou2025visuallanguagemodelknowledgedistillation}
& CLIP-based IQA teacher
& Compact IQA student
& Modality-adaptive KD
& White-box
& IQA datasets
& Image Quality Assessment \\

Hide-to-See \cite{yu2026hideseereasoningprefixmasking}
& Strong reasoning VLM
& Compact reasoning VLM
& Prefix masking + logit distillation
& White-box
& Multimodal reasoning data
& Multimodal reasoning benchmarks \\

\bottomrule
\end{tabularx}
\caption{Structured Comparison of Logit-Distillation Methods}
\label{tab:logit_distillation}
\end{table*}


\begin{table*}[t]
\centering

\small
\setlength{\tabcolsep}{4pt}
\renewcommand{\arraystretch}{1.0}

\begin{tabularx}{\textwidth}{
@{}
p{1.9cm}
p{2.0cm}
p{2.0cm}
p{2.8cm}
p{1.2cm}
p{2.3cm}
X
@{}
}
\toprule

\textbf{Method}
& \textbf{Teacher}
& \textbf{Student}
& \textbf{Signal}
& \textbf{Access}
& \textbf{Data}
& \textbf{Eval} \\

\midrule

Layerwised Multimodal KD \cite{WANG2024106272}
& Large VLM (e.g.\ UNITER)
& Small VLM
& Layer-wise hidden alignment + modality losses
& White-box
& Multi-task VL corpora
& VQA, NLVR, ITR, VE \\

KD-VLP \cite{Liu2021KDVLPIE}
& Large VLM w/ object features
& One-stream VLM
& Object-guided MVM + phrase-region alignment
& White-box
& VG, COCO, SBU
& VQA, NLVR, ITR \\

Masked Distillation \cite{MaskedDistill}
& Foundation VL models
& CLIP ViT-B/16
& Masked KD with dense patch supervision
& White-box
& YFCC15M + CC12M
& Zero-shot classification, retrieval, segmentation \\

TinyViT \cite{Wu2022TinyViTFP}
& Large ViT
& Tiny ViT
& Distillation-token pretraining
& White-box
& ImageNet-1K
& Image classification \\

Compressing VL Models \cite{Fang2021CompressingVM}
& Large VLM w/ detector
& Small VLM
& Attention + feature alignment
& White-box
& VL-7M corpus
& COCO captioning, VQA \\

MiniVLM \cite{Wang2020MiniVLMAS}
& Large VLMs
& Compact VLM
& Pseudo-label distillation + efficient encoder
& Black-box
& COCO, VG, OpenImages
& Captioning, VQA, ITR \\

VITA-VLA \cite{dong2025vita}
& Action-expert VLA
& VLM + action token
& Action-space distillation
& White-box
& Manipulation data
& LIBERO robot benchmarks \\

Shallow-$\pi$ \cite{jeon2026shallow}
& Full-depth VLA
& Shallow VLA
& Layer-wise feature KD + trajectory imitation
& White-box
& Simulated robotics data
& Manipulation success rate \\

CEED-VLA \cite{song2025ceed}
& Full VLA
& Early-exit VLA
& Consistency KD + mixed-label supervision
& White-box
& Driving instruction data
& Simulated and real robot tasks \\

CLIPSelf \cite{wu2023clipself}
& CLIP ViT
& Dense-feature CLIP
& Crop-patch cosine alignment
& White-box
& COCO, VG
& Open-vocab detection/segmentation \\

MaskCLIP \cite{dong2023maskclip}
& CLIP (full-image view)
& CLIP (masked view)
& Masked self-distillation of patch representations
& White-box
& Image-text pretraining data
& Zero-shot classification, retrieval, linear probing \\

FineCLIP \cite{jing2024fineclip}
& CLIP (global features)
& Region-based CLIP
& Global-to-region self-distillation
& White-box
& COCO + generated region-text pairs
& Dense prediction, image-text retrieval \\

LP-OVOD \cite{pham2024lp}
& CLIP (RN50)
& Faster R-CNN + CLIP
& Similarity distillation via pseudo labels
& Black-box
& COCO train split
& Open-vocab detection \\

VLM-OOD \cite{li2023distillingood}
& Large CLIP
& Small vision model
& Hidden-state KD for OOD robustness
& White-box
& Multi-domain images
& OOD image classification \\

Masters \cite{lee2025masking}
& InternVL3.5 38B
& Smaller VLM (2B/4B)
& Masked teacher KD + RL
& White-box
& Multimodal reasoning data
& MMBench-style reasoning tasks \\

PracticalDG \cite{Chen2024PracticalDGPD}
& CLIP
& Small vision model
& Perturbation distillation
& White-box
& PACS, OfficeHome, etc.
& Domain generalization \\

DLIP \cite{kuang2023dlip}
& Large VLM
& Prompt-enhanced VLM
& Prompt-interaction hidden KD
& White-box
& VL pretraining corpora
& Retrieval, VQA \\

LinMU \cite{wang2026linmumultimodalunderstandinglinear}
& Transformer VLM
& Linear-attn VLM
& Hidden/logit regression
& White-box
& CC, WebQA, etc.
& VQA, long-video QA \\

ProDistill \cite{11461281}
& Fine-tuned teacher
& Merged student
& Progressive layer-wise KD
& White-box
& Few-shot task data
& Vision/NLP few-shot tasks \\

Drive-KD \cite{lian2026drivekdmultiteacherdistillationvlms}
& Multi-capability VLMs
& Small driving VLM
& Multi-teacher attention distillation
& White-box
& DriveBench logs
& Autonomous driving tasks \\

SF-CLIP \cite{11461615}
& Text-to-image generative model
& CLIP + Q-Former modules
& MLP-mapped feature regression (MSE)
& White-box
& Style-diverse image--text pairs
& Style and complex-scene retrieval \\

\bottomrule
\end{tabularx}
\caption{Structured Comparison of Hidden-State Distillation Methods}
\label{tab:hidden-distillation}
\end{table*}



\begin{table*}[t]
\centering
\small
\setlength{\tabcolsep}{4pt}
\renewcommand{\arraystretch}{1.15}

\resizebox{\textwidth}{!}{
\begin{tabularx}{1.05\textwidth}{
@{}
p{2.0cm}
p{2.1cm}
p{2.0cm}
p{2.9cm}
p{1.3cm}
p{2.4cm}
X
@{}
}
\toprule

\textbf{Method}
& \textbf{Teacher}
& \textbf{Student}
& \textbf{Signal}
& \textbf{Access}
& \textbf{Data}
& \textbf{Eval} \\

\midrule

Visual Program Distillation \cite{Hu2023VisualPD}
& Proprietary VLM APIs
& Visual program executor
& Program-trace distillation
& Black-box
& Teacher-generated reasoning programs
& Visual reasoning, compositional VQA \\

ShareGPT4V \cite{chen2024sharegpt4v}
& GPT-4V
& Conversational VLMs
& Instruction-response distillation
& Black-box
& GPT-4V-generated image conversations
& MMBench, MMMU, MM-Vet, VQA \\

MiniGPT-4 \cite{Zhu2023MiniGPT4EV}
& BLIP-2 + ChatGPT supervision
& Lightweight aligned VLM
& Caption and conversational supervision
& Black-box
& Image-caption and dialogue data
& Captioning, multimodal chat, VQA \\

ALLaVA \cite{chen2024allava}
& GPT-4V
& Open-source LVLM
& Synthetic instruction distillation
& Black-box
& Generated multimodal instruction data
& Instruction following, VQA \\

PCoreSet \cite{kang2025pcoreset}
& Proprietary VLM
& Compact downstream VLM
& Prediction-guided coreset distillation
& Black-box
& Unlabeled multimodal coreset
& Visual understanding, adaptation \\

CLIP-Embed-KD \cite{nair2024clip}
& CLIP embedding API
& Lightweight vision encoder
& Embedding-space distillation
& Black-box
& Image-text embedding datasets
& Retrieval, zero-shot classification \\

RLDG \cite{xu2024rldg}
& Large VL teacher
& DG student model
& Response-level distillation
& Black-box
& Multi-domain image datasets
& Domain generalization \\

HierKD \cite{ma2022open}
& Open-vocabulary detector
& Compact OV detector
& Hierarchical semantic distillation
& Black-box
& OV detection datasets
& Open-vocabulary object detection \\

OV-OD \cite{rasheed2022bridging}
& CLIP-based OV teacher
& OV detector
& Cross-modal semantic distillation
& Black-box
& Detection + VL pretraining data
& Open-vocabulary object detection \\

LVLM2P \cite{lee2025sample}
& Large LVLM
& Prompt-based compact LVLM
& Prompt distillation
& Black-box
& Teacher-generated instruction data
& Multimodal instruction following \\

Online ICD \cite{kang2026onlineincontextdistillationlowresource}
& Proprietary multimodal API
& In-context learner
& Online response distillation
& Black-box
& Low-resource multimodal tasks
& Few-shot multimodal reasoning \\

Switch-KD \cite{sun2026switchkdvisualswitchknowledgedistillation}
& Generative VLMs
& Compact generative VLM
& Visual-switch response distillation
& Hybrid
& Multimodal instruction tuning data
& MMBench, MMMU, VQA, MME \\

\bottomrule
\end{tabularx}
}
\caption{Structured Comparison of Black-box Teacher Accessibility Distillation Methods}
\label{tab:blackbox_distillation}
\end{table*}

\begin{table*}[t]
\centering
\resizebox{\textwidth}{!}{
\begin{tabular}{p{2.8cm}p{2.5cm}p{2.4cm}p{3.3cm}p{1.6cm}p{2.6cm}p{3.0cm}}
\toprule
\textbf{Method} & \textbf{Teacher Type} & \textbf{Student Type} & \textbf{Distillation Signal} & \textbf{Teacher Access} & \textbf{Training Data} & \textbf{Eval Task} \\
\midrule

A Sentence Speaks \cite{Huang2023ASS}
& CLIP image-text model
& Smaller vision model
& Align image embedding to CLIP text embedding (cross-modal distance)
& White-box
& Multiple domain generalization datasets (PACS, VLCS, etc.)
& Domain generalization (unseen-domain classification) \\

VLKD \cite{Dai2022EnablingMG}
& CLIP dual-stream VLM
& BART (auto-regressive LLM)
& Vision-language distillation (contrastive + text-text distance)
& White-box
& Conceptual Captions (3M image-text pairs)
& Zero-shot VQA, zero-shot captioning \\

Distilling CLIP w/ Dual Guidance \cite{DualguidanceCLIP}
& CLIP image-text model
& ResNet-50 visual encoder
& Linguistic body-shape guidance + MSE visual feature distillation
& White-box
& Synthetic 3D human shape images + ReID images
& Cloth-changing person re-ID \\

Unsupervised KD via Local Repr. \cite{UnsupervisedKDLocal}
& Large VLM (e.g. CLIP-L/14)
& Compact vision encoder
& Global and local feature distillation (contrastive, patch alignment)
& White-box
& Unlabeled image datasets
& Zero-shot classification, representation learning \\

TE-VLM \cite{liang2025tevlm}
& ResNet-50 (vision model)
& ResNet-34 (smaller vision model)
& Logit distillation + Transfer Entropy reward
& White-box
& Unlabeled images (e.g. Food-101)
& Zero-shot image classification (Food-101) \\

GLaD \cite{guo2025glad}
& Frozen geometry-aware ViT (VGGT)
& Vision-language action model (LLM with visual input)
& Align LLM visual tokens with VGGT geometric features
& White-box
& Bridge (vision-language-action) dataset
& Vision-language action (LIBERO robotics tasks) \\

FD-VLA \cite{zhao2026fdvla}
& Force sensor signals (contact data)
& Vision-language action model
& Force token distillation via query-conditioned module
& White-box
& Contact-rich manipulation dataset (vision + force)
& Contact-rich manipulation tasks \\

OV-OD \cite{rasheed2022bridging}
& CLIP image-text model
& Open-vocabulary object detector (e.g. Faster R-CNN)
& Object-centric CLIP embedding alignment (pseudo-labeling)
& White-box
& Detection datasets (COCO, LVIS)
& Open-vocabulary object detection \\

VLV \cite{zhang2025vision}
& CLIP image-text model
& Vision backbone (e.g. ResNet for detection/segmentation)
& Vision-language latent alignment (dense matching)
& White-box
& Image-text pairs or detection data
& (Open-vocab) object detection or segmentation \\

LVLM2P \cite{lee2025sample}
& Large VLM (vision-language LLM)
& Reinforcement learning policy network
& Teacher action supervision (instruction distillation)
& Black-box
& Environment trajectories from vision tasks
& Vision-language reinforcement learning tasks \\

Prompt-stable KD \cite{MALLA2026108885}
& CLIP-based vision-language model
& Prompt-tuned classification model
& Logit distillation + prompt stability regularization
& White-box
& Unlabeled image datasets (target domains)
& Domain generalization, zero-shot classification \\

VLM-KD-IQA \cite{hou2025visuallanguagemodelknowledgedistillation}
& Fine-tuned CLIP for IQA
& Small IQA model (CNN)
& Quality-prompt guided distillation (modality-adaptive)
& White-box
& Image quality assessment datasets
& Image quality assessment \\

FLARE \cite{xie2026flarelearningfutureawarelatent}
& Pre-trained VLM (e.g. CLIP)
& Driving model encoder (latent predictor)
& Future latent prediction (self-supervised, no language)
& White-box
& Unlabeled driving trajectory data
& Autonomous driving control \\

DAIT \cite{he2026daitdistillationvisionlanguagemodels}
& Large vision-language model
& Smaller vision-language model
& Cross-modal feature alignment (transformers)
& White-box
& Large-scale image-text corpus
& VQA, captioning \\

\bottomrule
\end{tabular}
}
\caption{Structured Comparison of Cross-modal Structural Compatibility Distillation Methods}
\label{tab:crossmodal_distillation}
\end{table*}

\end{document}